\pdfoutput=1
\documentclass[11pt]{article}
\usepackage{baton_arxiv}

\begin{document}

\makebatontitle%
  {PREPRINT \;\;$\cdot$\;\; MULTIMODAL SYSTEMS \& MECHANISTIC INTERPRETABILITY}%
  {December 2026}%
  {\baton{}: Full-FOV Visual KV Group Selection for Unseen Multi-Turn Queries in Vision-Language Models}%
  {\textbf{Xiyao Wang},\; \textbf{Peijiang Yuan},\; \textbf{Haoran Wang},\; \textbf{Feng Su}$^{\ast}$}%
  {Embodied Intelligence Robotics Institute, Beihang University \;\;$\cdot$\;\; $^{\ast}$Corresponding author\\[2pt]
   Inference SDK and pre-calibrated masks are available below.\\[6pt]
   \linkpill{\faGithub}{https://github.com/BHSF35/BatonKV}{Code \& Mask Zoo}\;\;
   \refpill{\faLayerGroup}{sec:exp}{8 VLMs (3B--32B) $\cdot$ 17 Benchmarks}\;\;
   \refpill{\faBolt}{sec:cap}{0 ms Online Head Scoring}}
\begin{abstractcard}
{\sffamily\bfseries\small\color{BatonBlue} ABSTRACT}\par\vspace{2pt}
\normalsize\linespread{1.08}\selectfont
Compressing a vision-language model's visual key-value (KV) cache before subsequent questions arrive can discard fine-grained details needed in later turns. \baton{} allocates visual KV along the grouped-query attention (GQA) head dimension: a static binary mask retains every visual position on selected KV groups and four uniform spatial anchors on remaining groups, keeping all text KV intact with zero online selection overhead. To select groups offline from $24$ GUI and $24$ document answer-only probes, we analyze pre-softmax $(1-m)$ sensitivity attenuation in GQA group sums, avoid it via post-softmax interpolation, and decompose deployment binarization cost into continuous loss plus hard Top-$K$ projection error. On Qwen3-VL-32B-Instruct under a unified four-task unseen-query follow-up average, \baton{} attains $83.23$ (two-round reference) and $83.75$ (one-round primary) versus $83.78$ for Full KV at $25\%$ groups ($\sim 25.5\%$ visual KV), beating Task-KV ($+49.30\pp$), KVzip ($+35.83\pp$), Ada-KV ($+24.01\pp$), official SynthDoG-1000 SparseMM ($+14.71\pp$), and DuoAttention-Text ($+8.40\pp$). At $15\%$ groups ($77/512$), \baton{} reaches $81.42$ ($82.06$ joint one-round), surpassing our fast zero-gradient variant (\baton{}-AttnMass) by $+4.75\pp$ on 32B and $+18.01\pp$ on 8B ($p=0.0001$). Across $12$ masks on $80$ GUI and $100$ strictly disjoint OCR pairs, counterfactual transplantation predicts held-out $15\%$ Macro-4 ($r=0.901, p=0.0005$) and out-of-distribution OSWorld-G ($r=0.934$). Under strict per-image physical INT8 $\le$-byte budgets ($0/350$ violations), reallocating saved cache to higher resolution boosts 32B grounding by $+28.5\pp$ on OSWorld-G and $+50.0\pp$ on ScreenSpot-Pro ($p=0.0001$), while gains narrow on coarse semantic benchmarks and hybrid architectures.
\end{abstractcard}

\noindent
\metriccard{BatonBlue}{83.2\% / 83.8\%}{32B Unified Macro-4 (2R / 1R)\\25\% Groups (Full: 83.8\%)}\hfill
\metriccard{BatonGoldDark}{+8.4 to +49.3 pp}{vs.\ Peer-Reviewed Baselines\\32B 25\% $\cdot$ 0 ms Selection}\hfill
\metriccard{BatonTeal}{+18.0 / +4.8 pp}{vs.\ \baton{}-AttnMass @15\%\\8B \& 32B ($p = 0.0001$)}\hfill
\metriccard{BatonNavy}{r = 0.901 / +50 pp}{12-Mask Causal ($p{=}5\text{e-}4$)\\32B Phys.\ INT8 Iso-KV\\0/350 Byte Violations}

\clearpage

\section{Introduction}\label{sec:intro}

Vision-language models (VLMs) such as \textsc{Qwen3-VL}~\cite{qwen3vl2025}, \textsc{Qwen2.5-VL}~\cite{bai2025qwen25vl}, and \textsc{InternVL3.5}~\cite{wang2025internvl35} increasingly serve multi-turn workflows in which a screenshot, scanned document, or video prefix is encoded once and queried repeatedly. Under a fixed head layout and precision, visual key-value (KV) cache memory grows linearly with visual token count, layer depth, and concurrent batch size, constraining input resolution, context length, and serving concurrency.

Existing KV compression approaches fall into four paradigms: (i)~\emph{query-dependent spatial eviction} (\textsc{FastV}~\cite{chen2024fastv}, \textsc{SnapKV}~\cite{li2024snapkv}, \textsc{PyramidKV}~\cite{cai2024pyramidkv}, \textsc{Ada-KV}~\cite{feng2025adakv}), which prunes tokens based on Turn-1 attention; (ii)~\emph{query-agnostic spatial eviction} (\textsc{KVzip}~\cite{kim2025kvzip}, \textsc{TailKeep}~\cite{pavlidis2026tailkeep}), which scores positions without seeing future queries; (iii)~\emph{continuous per-head spatial allocation} (\textsc{SparseMM}~\cite{wang2025sparsemm}), which varies spatial keep lengths across heads; and (iv)~\emph{binary or heterogeneous head-wise caching} (\textsc{DuoAttention}~\cite{xiao2025duoattention}, \textsc{RazorAttention}~\cite{tang2024razorattention}, \textsc{Task-KV}~\cite{he2026taskkv}, and contemporaneous spatial-reasoning work by Cai et al.~\cite{cai2026spatialxai}), which retains full context on selected heads while aggressively compressing the rest.

When compression happens irreversibly before unseen follow-up questions arrive, spatial eviction can delete target patches needed by later queries---an error mode we term \emph{unseen-query collapse}. While head-wise heterogeneous caching avoids spatial holes on intact heads, \emph{how those heads are selected} proves decisive under tight visual budgets. On \textsc{Qwen3-VL-32B-Instruct}, our visual adaptation of \textsc{Task-KV}~\cite{he2026taskkv} reaches $33.94$ unified four-task macro accuracy at $25\%$ visual KV ($16.29$ at $15\%$) while incurring $80.3\,$ms online selection latency; \textsc{DuoAttention}~\cite{xiao2025duoattention} distilled via hidden-state MSE on the exact same $48$ visual calibration images drops from $77.97$ at $25\%$ to $39.64$ at $15\%$; and official $1{,}000$-image SynthDoG \textsc{SparseMM}~\cite{wang2025sparsemm} drops to $56.96\%$ cross-quadrant GUI accuracy ($68.52$ macro) at $25\%$. Meanwhile, contemporaneous studies~\cite{cai2026spatialxai,park2026retrieval,chen2026seen} independently observe visual head specialization and multi-turn cache fragility, making it essential to isolate which algorithmic choices---scoring objective, gate parameterization, static anchors versus dynamic token selection, and binary versus continuous allocation---actually drive unseen-query multi-turn fidelity.

\begin{figure}[t]
\centering
\includegraphics[width=\textwidth]{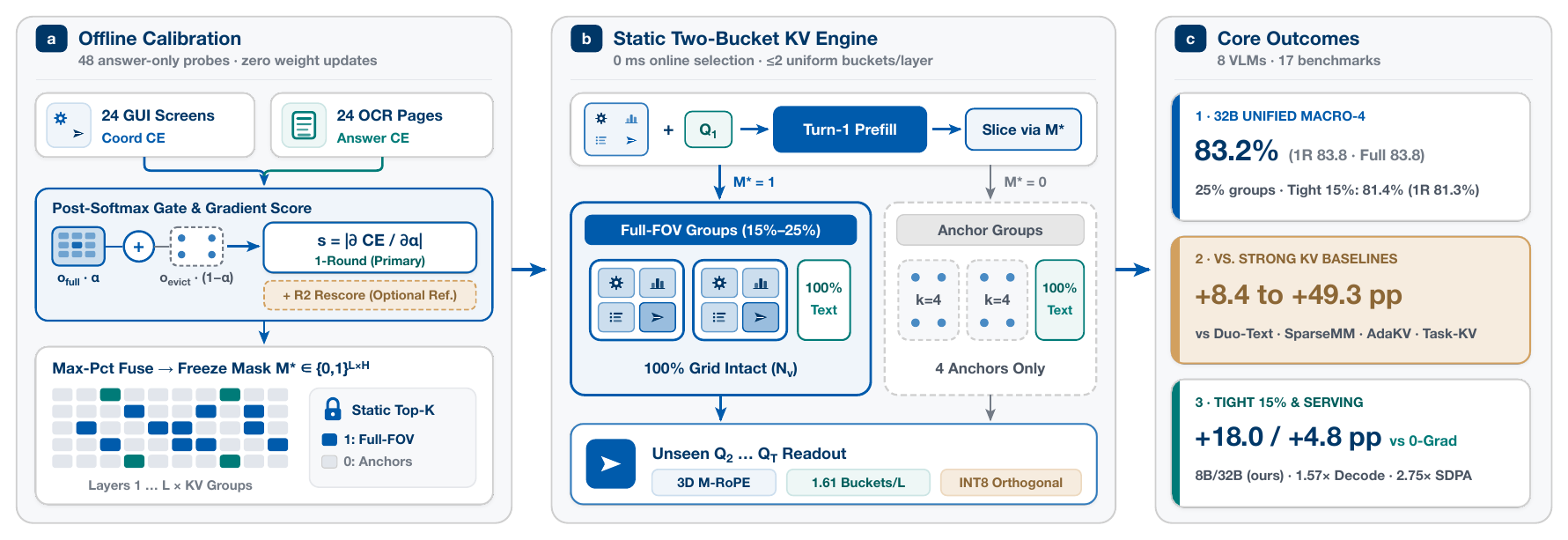}
\caption{\textbf{Overview of \baton{}.} (a)~\emph{Offline GQA Group Calibration}: from $24$ GUI (bounding-box center coordinate CE) and $24$ OCR two-turn answer-only probes (no OCR word boxes or inference-time boxes), \baton{} profiles every GQA KV group via post-softmax linear interpolation (primary one-round scoring; optional two-round rescore reference) and freezes a static binary mask $M^* \in \{0,1\}^{L\times H_{\text{kv}}}$. (b)~\emph{Static Two-Bucket KV Engine}: after lossless Turn-1 causal prefill preserving exact $A_1$, each layer splits visual KV into at most two uniform length buckets---$100\%$ full-FOV visual tokens ($N_v$) on selected groups ($M^*=1$) and $K_{\text{sink}}=4$ uniform spatial anchors on remaining groups ($M^*=0$)---retaining $100\%$ text KV across all groups with zero online selection cost and full orthogonality to physical \textsc{INT8} storage. (c)~\emph{Verified Core Outcomes}: unified four-task unseen-query multi-turn averages across $32$B and $8$B models against peer-reviewed KV compression baselines.}
\label{fig:overview}
\end{figure}

Fig.~\ref{fig:overview} outlines \baton{}. Rather than discarding patches uniformly across heads or running costly online token scoring, \baton{} concentrates visual KV memory into a sparse, frozen subset of full-FOV GQA KV groups ($M^*_{l,h}=1$) and reduces redundant groups ($M^*_{l,h}=0$) to $4$ uniform spatial anchors plus intact text KV. Our contributions are threefold:

\begin{itemize}
\item \textbf{Unified Unseen-Query Evaluation and Controlled Factor Decoupling.} Across $8$ VLMs ($3$B--$32$B) and $17$ benchmarks, we establish a unified four-task unseen-query evaluation comparing peer-reviewed strong baselines (\textsc{Task-KV}, \textsc{KVzip}, \textsc{Ada-KV}, official SynthDoG-$1{,}000$ \textsc{SparseMM}, and \textsc{DuoAttention}) under matched visual KV budgets. Through exact fixed-multiset rank swaps and controlled $3\times 2$ cross-factor experiments on $8$B and $32$B (separating head source from static anchors vs.\ online dynamic foreground selection), we isolate head selection from layout and uncover strong head-by-budget interaction ($+15.58\pp$ on $8$B and $+4.04\pp$ on $32$B vs.\ our fast zero-gradient variant \baton{}-AttnMass from $25\%$ to $15\%$, $p=0.0001$), while mapping honest parity boundaries on coarse semantic CV and hybrid linear+full attention models.
\item \textbf{GQA Softmax Saturation Boundary, Binarization-Cost Theory, and One-Round Answer-CE Selection.} We prove that pre-softmax gating attenuates single-query first-order sensitivity by $(1-m)$, extend the identity to GQA group sums $g_{\mathrm{pre}}=\sum_r(1-m_r)u_r$ (highlighting empirical boundary conditions on $32$B), and formalize hard Top-$K$ \emph{deployment binarization cost} $\Delta L_{\mathrm{hard}}=\Delta L_{\mathrm{soft}}+\Delta R$. Controlled $4$B/$8$B fixed-Turn-1 diagnostics show that hidden-state MSE incurs $+0.177$--$+0.340$ nats/token extra in-domain binarization error after projection, explaining why parameter-free one-round answer cross-entropy gradients match or outperform both iterative mask optimization and two-round rescoring ($83.75$ at $25\%$; $81.31$ MaxPct / $82.06$ Joint at $15\%$ on $32$B).
\item \textbf{Predictive Causal Transplantation, Physical Serving, and Strict Physical-Byte Resolution Reallocation.} Counterfactual visual-KV transplantation on $32$B shows that $77/512$ selected groups ($15\%$) transfer $98.75\%$ GUI donor hits and $96.46$ strictly disjoint-page document ANLS ($+11.86\pp$ over \baton{}-AttnMass, $p=0.0005$) versus $0.00\%$ and $12.11$ for the complementary $435$ groups; across $12$ diverse masks, transplantation strongly predicts held-out $15\%$ compression Macro-4 ($r=0.901$, $p=0.0005$) and out-of-distribution OSWorld-G ($r=0.934$). In physical $32$B serving, \baton{} reduces SDPA latency $2.75\times$ ($14.6 \to 5.3\,$ms) and raises peak decode throughput $1.57\times$ ($787 \to 1{,}238$ tok/s), while strict per-image physical \textsc{INT8} $\le$-byte reallocation ($0/350$ violations) boosts $32$B grounding by $+28.5\pp$ on OSWorld-G and $+50.0\pp$ on ScreenSpot-Pro ($p=0.0001$).
\end{itemize}

\section{Related Work}\label{sec:related}

\subsection{Visual Token Pruning and Spatial Compression}
\textsc{FastV}~\cite{chen2024fastv} ranks image tokens by received attention and prunes $50\%$ after layer~2, while \textsc{TokenPacker}~\cite{li2025tokenpacker} compresses visual features at the projector ($75\%$--$89\%$ token reduction in LLaVA settings). In language modeling, \textsc{H2O}~\cite{zhang2023h2o} preserves recent tokens and heavy hitters, \textsc{SnapKV}~\cite{li2024snapkv} scores earlier positions from an observation window near the prompt end, and \textsc{PyramidKV}~\cite{cai2024pyramidkv} tapers budgets monotonically with depth. For query-agnostic visual caches, the preprint \textsc{TailKeep}~\cite{pavlidis2026tailkeep} selects shared visual tokens via value-energy spectral tails; we focus our primary comparisons on peer-reviewed baselines and include supplementary \textsc{TailKeep} results in Appendix~\ref{app:abl}.

\subsection{Query-Agnostic and Adaptive KV Cache Eviction}
\textsc{KVzip}~\cite{kim2025kvzip} (NeurIPS~2025 Oral) scores text KV entries via context reconstruction attention; our visual adaptation generates up to $24$ image-description tokens before $Q_1$ and scores visual positions by maximum reconstruction attention. \textsc{Ada-KV}~\cite{feng2025adakv} (NeurIPS~2025) redistributes per-layer eviction budgets across heads from observation-window attention. \textsc{Task-KV}~\cite{he2026taskkv} (TPAMI~2026) differentiates heterogeneous and non-heterogeneous heads by semantic outlier distance from a within-layer center, retaining full caches for heterogeneous and center heads while allocating depth-weighted low-budget caches elsewhere. We implement a visual adaptation of \textsc{Task-KV}'s full allocation rules (Eqs.~12--17 of~\cite{he2026taskkv}) as well as a tuned middle-layer variant in Section~\ref{sec:exp}, archiving simpler outlier-only ablations in Appendix~\ref{app:abl}.

\subsection{Head-Wise Sparsity, Visual Retrieval Heads, and Contemporaneous Work}
Gradient-based head sensitivity dates to Michel et al.~\cite{michel2019sixteen}, and causal localization in Transformers to Meng et al.~\cite{meng2022rome}. For long-context LLMs, \textsc{StreamingLLM}~\cite{xiao2024streamingllm} keeps attention sinks and local windows, Wu et al.~\cite{wu2025retrievalhead} identify sparse retrieval heads, \textsc{RazorAttention}~\cite{tang2024razorattention} pairs intact retrieval heads with compensation tokens, \textsc{HeadKV}~\cite{fu2025headkv} allocates continuous head budgets via retrieval/reasoning scores, and \textsc{DuoAttention}~\cite{xiao2025duoattention} (ICLR~2025) introduces post-softmax mixing between full and streaming branches trained by hidden-state MSE distillation on synthetic passkeys. In multimodal LLMs, \textsc{SparseMM}~\cite{wang2025sparsemm} (ICCV~2025) profiles visual head responses using OCR bounding boxes on $1{,}000$ SynthDoG images and applies unequal per-head SnapKV budgets, while \textsc{HybridKV}~\cite{zeng2026hybridkv} combines head classification with dynamic chunk retrieval.

Three contemporaneous preprints relate closely to our setting. Park et al.~\cite{park2026retrieval} study visual retrieval heads and their causal localization role; Chen et al.~\cite{chen2026seen} audit visual KV memory decay across multi-turn dialogs; and Cai et al.~\cite{cai2026spatialxai} (Dec.~2026) independently optimize a static GQA-level visual head mask via Gumbel-Sigmoid STE on answer cross-entropy for spatial reasoning, pairing intact heads with online text-conditioned foreground tokens and multi-granularity layer pruning. \baton{} shares post-softmax output mixing with \textsc{DuoAttention} and the GQA binary head-allocation skeleton with \textsc{DuoAttention} and Cai et al.~\cite{cai2026spatialxai}. Rather than claiming the two-bucket cache skeleton as novel in isolation, our contribution establishes \emph{why} post-softmax answer-CE gradient scoring avoids both softmax attenuation and iterative binarization collapse under tight visual budgets, and systematically decouples head selection from dynamic token selection in controlled $3\times 2$ experiments (Section~\ref{sec:abl}).

\subsection{KV Quantization and Efficient Attention Systems}
\textsc{KIVI}~\cite{liu2024kivi}, \textsc{KVQuant}~\cite{hooper2024kvquant}, and \textsc{PrefixQuant}~\cite{chen2026prefixquant} compress cached keys and values along the numerical precision axis, while \textsc{TCA-Attention}~\cite{you2026tca} jointly optimizes prefill and decode attention. Systems such as \textsc{FlashAttention-2}~\cite{dao2024flashattention2}, GQA~\cite{ainslie2023gqa}, \textsc{PagedAttention}~\cite{kwon2023vllm}, and \textsc{SGLang}~\cite{zheng2024sglang} optimize attention execution and paged memory layout. \baton{}'s static two-bucket head mask is orthogonal to precision quantization and paged storage, composing directly with physical \textsc{INT8} KV caches.

\Needspace{7\baselineskip}
\section{Unseen-Query Collapse in Multi-Turn Visual Reasoning}\label{sec:collapse}

\subsection{Strict Unseen-Query Evaluation Protocol}
When compression occurs after seeing the test query, attention scores reveal the target region. We instead study unseen follow-ups under the \emph{Strict Unseen-Query Protocol}:
\begin{enumerate}
\item \textbf{Compression Timing, No Re-Encoding, and Intact Text KV.} By default, the model runs full causal prefill on $[I, Q_1]$, preserves the exact Turn-1 answer $A_1$, and irreversibly slices the visual KV cache \emph{immediately after Turn-1 prefill} before any follow-up $Q_2$ is revealed (in prefix-only benchmarks and \textsc{KVzip}, compression precedes $Q_1$). Follow-up turns $Q_2,\dots,Q_T$ attend only to the compressed cache without re-encoding $I$. Every method retains $100\%$ of conversation text KV across all layers, heads, and turns.
\item \textbf{Three-Level Budget Accounting.} To avoid conflating head sparsity with physical storage, we separately report: (i)~the \emph{full-FOV KV group fraction} $K/(LH_{\text{kv}})$ (e.g., $128/512=25.00\%$, $77/512=15.04\%$ on $32$B), (ii)~the \emph{per-task actual retained visual KV ratio} $\rho_{\text{vis}}$ including anchors (e.g., $25.46\%$ on DocVQA and $25.93\%$ on ScreenSpot at $25\%$ groups; $15.56\%$ / $16.09\%$ at $15\%$), and (iii)~effective or physical MiB including FP16 scales where quantized. Modeled INT8 resolution costs are explicitly distinguished from physical INT8 serving measurements.
\item \textbf{Unified Four-Task Unseen-Query Metric.} Across all main $8$B and $32$B evaluations, we report a single unified \emph{Macro-4} score averaging four equal-weight unseen-query follow-up metrics on a $0$--$100$ scale: \textsc{DocVQA}~\cite{mathew2021docvqa} follow-up ANLS ($\times 100$), \textsc{ChartQA}~\cite{masry2022chartqa} follow-up accuracy, \textsc{ScreenSpot}~\cite{cheng2024seeclick} \emph{Cross-Quadrant (XQ)} accuracy (follow-ups whose target lies in a different spatial quadrant from $Q_1$'s target), and \textsc{OSWorld-G}~\cite{xie2025osworldg} all-follow-up grounding accuracy.
\end{enumerate}

\subsection{Cross-Quadrant Grounding Collapse and Long-CoT Inflation}
\begin{figure}[!htbp]
\centering
\includegraphics[width=\textwidth]{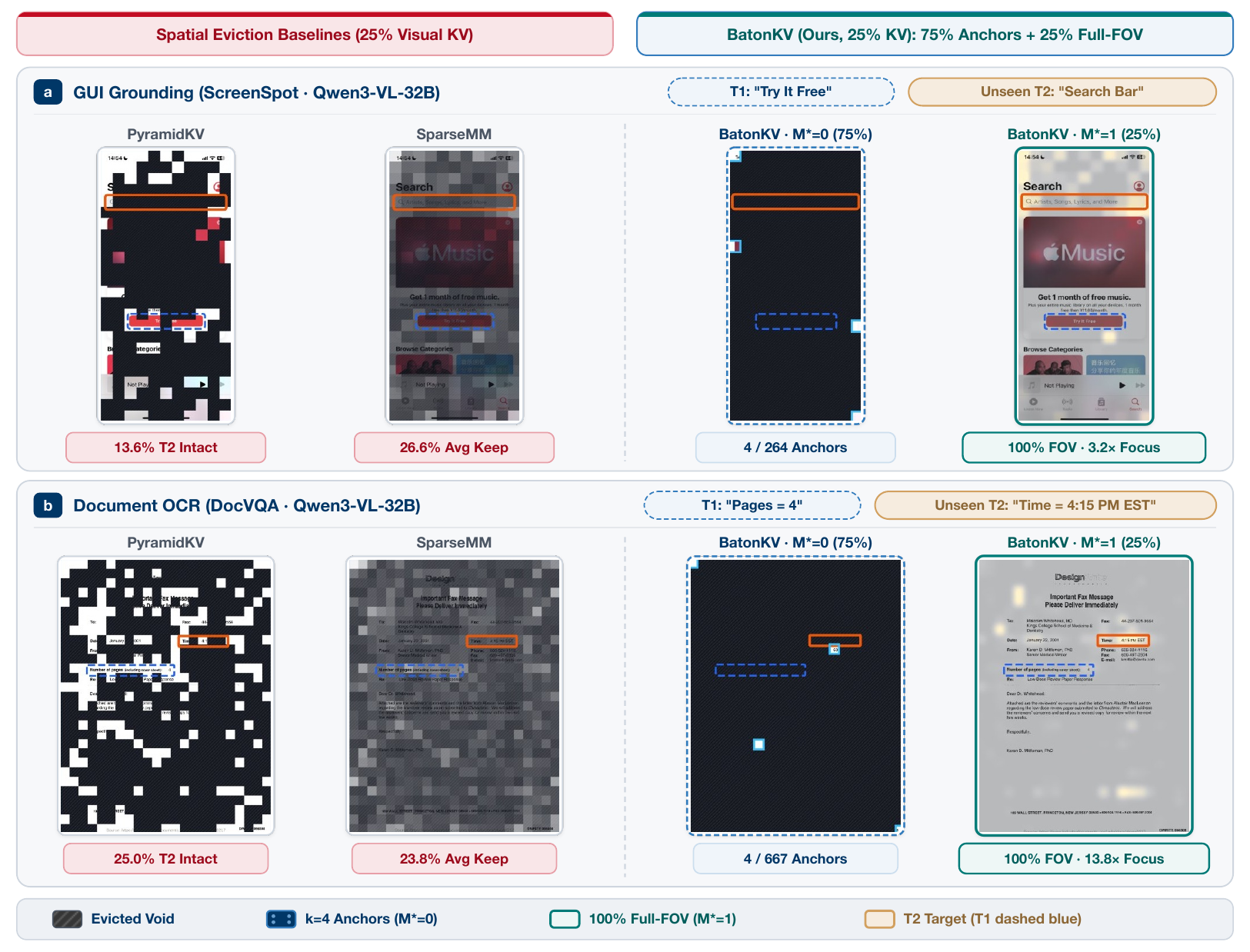}
\caption{\textbf{Qualitative visual KV retention at $25\%$ on \textsc{Qwen3-VL-32B}.} After Turn-1 prefill on a different region (dashed blue), \baton{}'s full-FOV groups ($M^*=1$) preserve all $264$ GUI or $667$ document positions with zero spatial holes, while pruned groups ($M^*=0$) retain $k=4$ uniform anchors. Gold marks the unseen Turn-2 target.}
\label{fig:kv_masking}
\end{figure}

Fig.~\ref{fig:kv_masking} visualizes why spatial eviction fails under unseen follow-up queries at a matched $25\%$ visual KV budget on a mobile GUI screen (\textsc{ScreenSpot}: Turn-1 \emph{``Try It Free''} $\to$ unseen Turn-2 \emph{``Search Bar''}) and a scanned document (\textsc{DocVQA}: Turn-1 \emph{``Pages = 4''} $\to$ unseen Turn-2 \emph{``Time = 4:15 PM EST''}). \textsc{PyramidKV} leaves only $13.6\%$--$25.0\%$ of unseen Turn-2 target patches intact, while \textsc{SparseMM} fragments retention across heads ($23.8\%$--$26.6\%$ average head retention inside the target box). \baton{} instead compresses $384$ redundant groups ($M^*=0$) to $k=4$ anchors and preserves $100\%$ of image patches with zero spatial holes on $128$ full-FOV groups ($M^*=1$), enabling $3.2\times$--$13.8\times$ Turn-2 attention concentration on the unseen target.

\begin{figure}[t]
\centering
\includegraphics[width=\textwidth]{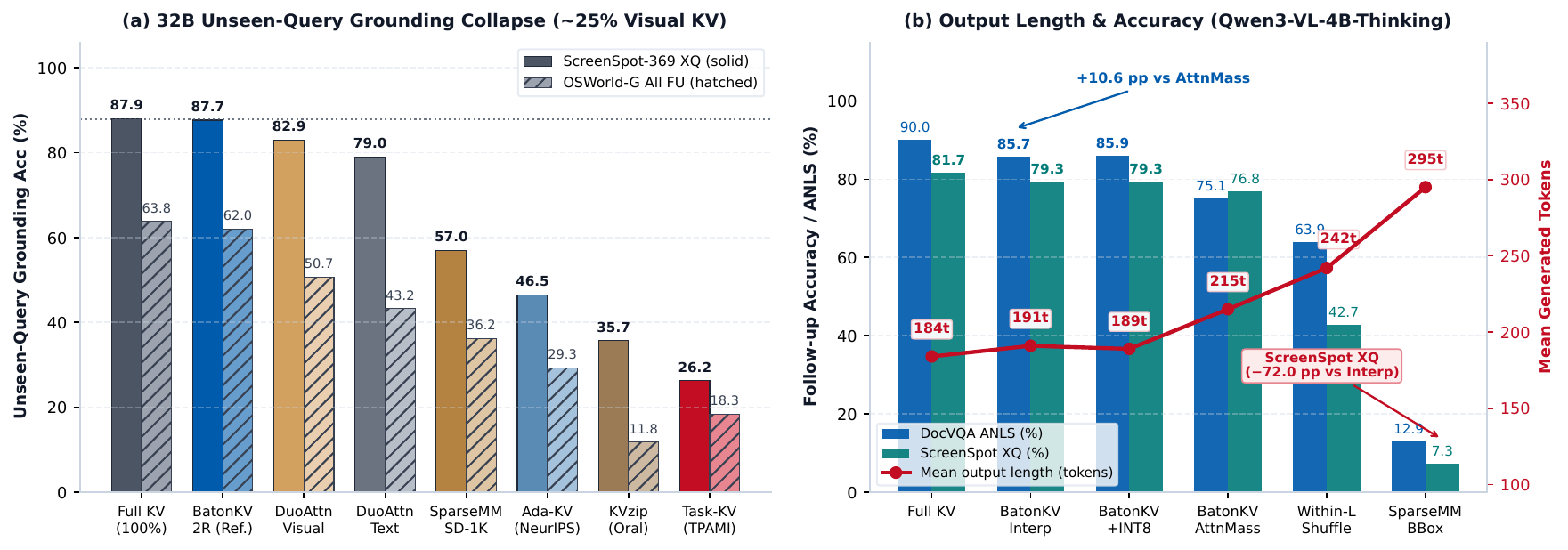}
\caption{\textbf{Unseen-query grounding collapse and Long-CoT output inflation.} (a)~\textsc{Qwen3-VL-32B-Instruct} at $\sim 25\%$ visual KV across peer-reviewed baselines (unified Table~\ref{tab:main32b} metrics: ScreenSpot-369 XQ and OSWorld-G all follow-ups). (b)~On \textsc{Qwen3-VL-4B-Thinking}, spatial eviction (\textsc{SparseMM-BBox}) collapses follow-up accuracy while inflating total generated tokens ($184 \to 295$, capped at $384$ tokens/turn across initial and follow-up turns).}
\label{fig:collapse}
\end{figure}

Fig.~\ref{fig:collapse}(a) quantifies the resulting unseen-query grounding collapse on \textsc{Qwen3-VL-32B-Instruct} at $\sim 25\%$ visual KV across peer-reviewed baselines. On \textsc{ScreenSpot-369} XQ and \textsc{OSWorld-G} all follow-ups, respectively, \textsc{Task-KV} (TPAMI'26 visual adaptation) drops to $26.25\%$ and $18.34\%$, \textsc{KVzip} to $35.70\%$ and $11.79\%$ (despite $1{,}384\,$ms image-description selection on DocVQA), \textsc{Ada-KV} to $46.46\%$ and $29.26\%$, official SynthDoG-$1{,}000$ \textsc{SparseMM} to $56.96\%$ and $36.24\%$, and \textsc{DuoAttention-Text} to $79.00\%$ and $43.23\%$. In contrast, \baton{} retains $87.66\%$ ($88.45\%$ one-round) and $62.01\%$ ($63.32\%$ one-round), tracking Full KV ($87.93\%$ / $63.76\%$).

\textbf{Long-CoT Reasoning Collapse.} On \textsc{Qwen3-VL-4B-Thinking} ($50$ DocVQA pages, $50$ ChartQA charts, $60$ ScreenSpot screens; Fig.~\ref{fig:collapse}(b)), missing visual evidence triggers severe accuracy loss accompanied by longer outputs~\cite{wei2022cot}: mean total generated length across initial and follow-up turns rises from $184$ tokens (Full KV) to $295$ tokens under \textsc{SparseMM-BBox} (capped at $384$/turn), while accuracy collapses to $12.94$ DocVQA ANLS and $7.32\%$ ScreenSpot XQ. \baton{}-Interp maintains $85.73$ DocVQA ANLS ($+10.64\pp$ over \baton{}-AttnMass) and $79.27\%$ ScreenSpot XQ at $191$ mean tokens. Representative failure excerpts appear in Appendix~\ref{app:ext} (Fig.~\ref{fig:cot_cases}).

\needspace{6\baselineskip}
\section{Mechanistic Evidence: Sparse Full-FOV Visual Relay Heads}\label{sec:mech}

To test whether fine-grained visual evidence is causally routed through a sparse, shared head subset, we perform controlled \emph{counterfactual visual-KV transplantation} on \textsc{Qwen3-VL-32B-Instruct} ($L=64, H_{\text{kv}}=8$, $512$ KV groups total).

\subsection{Counterfactual Visual-KV Transplantation Protocol}
We construct two strictly filtered counterfactual suites of $N=80$ verified image pairs each:
\begin{itemize}
\item \textbf{GUI half-swap ($80$ of $90$ screened pairs).} We swap top and bottom screen halves, excluding targets crossing the midpoint. Both images share the identical Turn-1 prompt; we retain the recipient text cache and overwrite visual KV on only the tested KV groups with donor KV. A pair is retained if no-swap prediction hits the recipient box and full transplantation hits the donor box. We report the fraction of pairs hitting the donor box after partial transplantation.
\item \textbf{DocVQA cross-page ($80$ of $84$ screened pairs).} We pair adjacent pages, resize the donor to recipient dimensions, keep the recipient Turn-1 prompt and answer history fixed, and ask the donor page's question at Turn-2. Pairs pass screening if full transplantation yields donor ANLS $\ge 0.8$ and no-swap yields $\le 0.2$. We report mean donor ANLS on a $0$--$100$ scale (note adjacent pairs may share a page).
\end{itemize}

\begin{figure}[t]
\centering
\includegraphics[width=\textwidth]{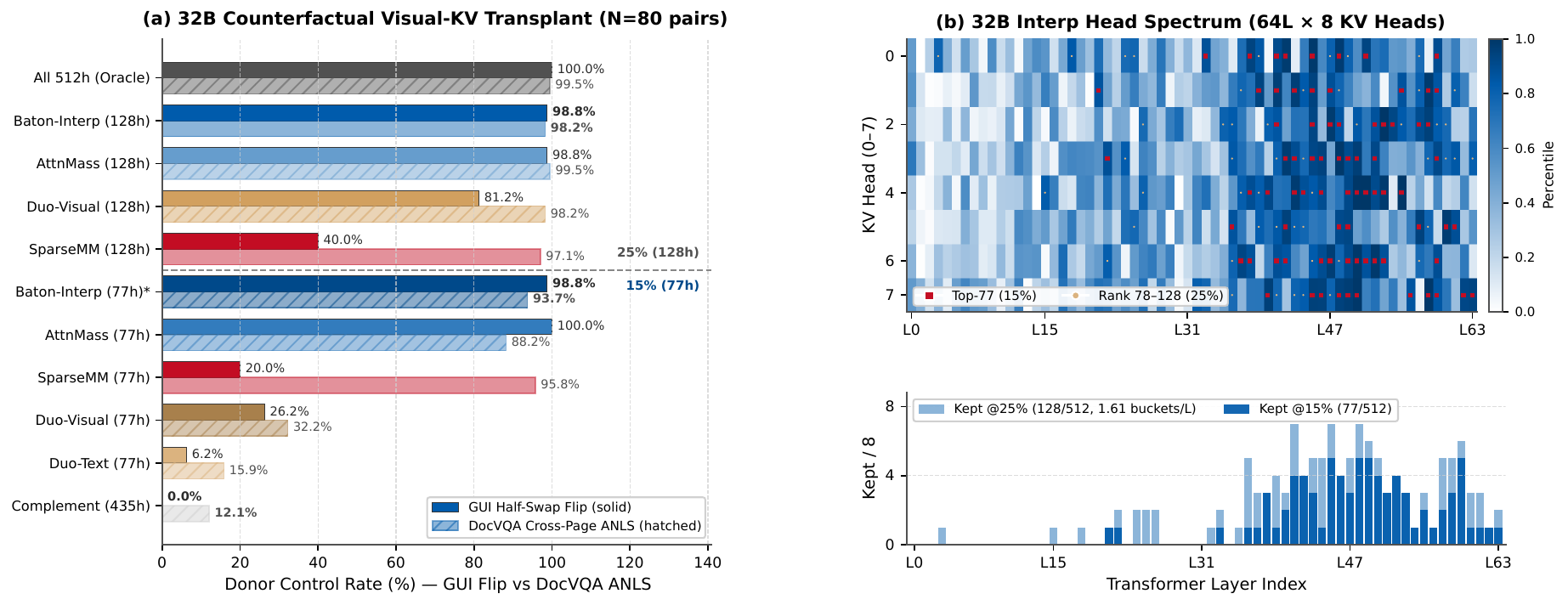}
\caption{\textbf{Counterfactual visual-KV transplantation on \textsc{Qwen3-VL-32B}.} (a)~GUI donor hits and mean document donor ANLS on two screened sets of $80$ pairs across equal subsets of $128$ ($25\%$) and $77$ ($15\%$) KV groups versus their complements ($384$ and $435$ groups). (b)~Normalized head importance heatmap and retained group count per layer.}
\label{fig:causal}
\end{figure}

\subsection{Transfer Rates, Task Specialization, and Inference Boundaries}
Fig.~\ref{fig:causal}(a) audits equal-head-count transplantation across \baton{}-Interp, \baton{}-AttnMass (our zero-gradient variant), \textsc{DuoAttention} (Text and Visual), \textsc{SparseMM}, and the unpruned complement:

\begin{enumerate}
\item \textbf{High concentration at $15\%$.} Transplanting the $77$ KV groups selected by \baton{}-Interp produces $79/80$ GUI donor hits ($98.75\%$) and $93.74/100$ mean document donor ANLS, whereas transplanting the complementary $435$ groups ($85\%$) produces $0/80$ GUI hits ($0.00\%$) and $12.11/100$ donor ANLS.
\item \textbf{Domain divergence across selection methods.} With $77$ groups, \textsc{SparseMM} achieves $95.77$ document donor ANLS (consistent with OCR-box profiling) yet only $20.00\%$ GUI hits, confirming that OCR and GUI rely on partially distinct head subsets. \textsc{Duo-Visual} MSE drops to $32.25$ ANLS and $26.25\%$ GUI hits ($+61.49\pp$ and $+72.50\pp$ in favor of \baton{}-Interp, $p=0.0001$; worst-case screened sensitivity bounds remain $+53.80$ and $+53.33\pp$ even under adversarial $[0,1]$ imputation for unretained pairs). \baton{}-AttnMass reaches $100\%$ GUI hits and $88.23$ ANLS; \baton{}-Interp's $+5.51$-point ANLS edge over \baton{}-AttnMass is statistically inconclusive (paired $95\%$ CI $[-1.80, +13.24]$, $p=0.152$).
\item \textbf{Non-contiguous layer profile.} Fig.~\ref{fig:causal}(b) maps all $64\times 8$ KV groups of \textsc{Qwen3-VL-32B}. Critical groups concentrate in middle-to-upper layers (L34--L58) while retaining sparse OCR glyph/spelling specialists in earlier (L15--L30) and very late (L59--L63) layers---explaining why contiguous layer-band pruning degrades DocVQA by $-12.7\pp$.
\end{enumerate}

\begin{takeaway}[Mechanistic Scope and Boundaries]
On screened responsive pairs under fixed Turn-1 history, the selected $77$ KV groups ($15\%$) transfer $98.75\%$ GUI donor hits and $93.74$ adjacent-pair ($96.46$ strictly disjoint-page) document ANLS, while the complementary $435$ groups transfer $0.00\%$ and $12.11$. These interventions establish strong conditional transfer and cross-task specialization without claiming individual head necessity or mask uniqueness.
\end{takeaway}

\subsection{Predictive Causal Transplantation Across 12 Masks and Strictly Disjoint Pages}\label{sec:b27}
To eliminate page sharing in the adjacent-pair audit and test whether causal transfer \emph{predicts} held-out compression performance rather than merely describing it post hoc, we construct a strictly disjoint $100$-page document suite ($100/112$ screened pairs, zero shared pages) alongside the $80$-pair GUI suite and evaluate $12$ diverse $15\%$ masks ($77/512$ groups): \baton{} (\textsc{2R}, \textsc{1R MaxPct}, \textsc{1R Joint}), \baton{}-AttnMass, \textsc{Duo-Visual CE}, \textsc{1R Pre-Softmax}, \textsc{SparseMM SD-1K}, adapted \textsc{Cai STE} (Dual and Bg-Only), \textsc{Duo-Visual MSE}, \textsc{Duo-Text}, and \textsc{Random 15\%} (full $12$-mask scores in Appendix~\ref{app:abl}, Table~\ref{tab:b27}).

\begin{figure}[t]
\centering
\includegraphics[width=\textwidth]{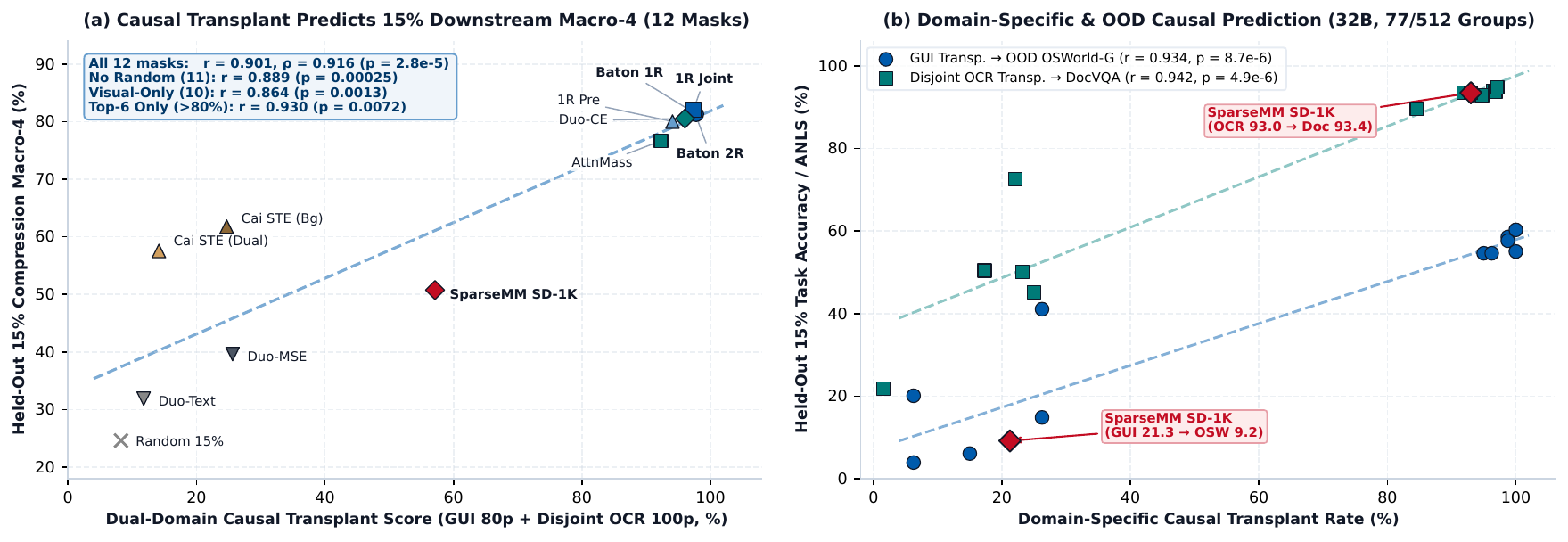}
\caption{\textbf{Predictive causal transplantation across 12 masks (32B, $77/512$ groups).} (a)~Dual-domain causal transfer ($80$ GUI + $100$ strictly disjoint OCR pairs) strongly predicts held-out $15\%$ Macro-4 compression across all $12$ masks ($r=0.901, \rho=0.916, p=0.0005$) and remains significant across every trimmed and family-excluded subset, including Top-6 high-performing masks ($r=0.930, p=0.0072$). (b)~Domain-specific routing: GUI transfer predicts out-of-distribution OSWorld-G ($r=0.934$) and disjoint OCR transfer predicts DocVQA ($r=0.942$), explaining \textsc{SparseMM SD-1K}'s sharp OCR-vs.-GUI divergence.}
\label{fig:b27}
\end{figure}

Fig.~\ref{fig:b27} establishes two rigorous mechanistic results:
\begin{enumerate}
\item \textbf{Significant OCR separation on $100$ strictly disjoint pages.} Eliminating adjacent-page overlap resolves the inconclusive $80$-pair comparison: \baton{} 2R ($96.46$ ANLS; \textsc{1R MaxPct} $96.81$) significantly outperforms \baton{}-AttnMass ($84.60$) by $+11.86\pp\;[+5.57,+18.76]$ ($p=0.0005$, $21$W/$4$L), exceeds \textsc{1R Pre-Softmax} ($91.94$) by $+4.52\pp\;[+0.19,+9.19]$ ($p=0.053$, $12$W/$5$L), and surpasses \textsc{Duo-Visual MSE} ($24.99$, $+71.47\pp$, $83$W/$0$L) and adapted \textsc{Cai STE} ($22.04$, $+74.42\pp$, $85$W/$0$L, both $p=0.0001$).
\item \textbf{Robust out-of-distribution predictive power.} Across all $12$ masks, dual-domain causal transfer predicts held-out $15\%$ Macro-4 with Pearson $r=0.9014$ ($\rho=0.9161, p=0.0005$), GUI transfer predicts out-of-distribution \textsc{OSWorld-G} ($r=0.9342, p=0.0003$), and disjoint OCR transfer predicts \textsc{DocVQA} ($r=0.9416, p=4.9\times 10^{-6}$) and out-of-distribution \textsc{ChartQA} ($r=0.8842, p=0.0001$). Crucially, predictive correlation survives every sensitivity ablation: excluding \textsc{Random} ($k=11$: $r=0.8891, p=0.0008$), excluding all masks scoring $<45$ ($k=9$: $r=0.8556, p=0.0082$), excluding the \baton{} family ($k=9$: $r=0.8572, p=0.0059$), excluding \textsc{Cai} ($k=10$: $r=0.9944, p=0.0001$), excluding \textsc{Duo} ($k=9$: $r=0.8619, p=0.0024$), and even within only the Top-6 high-performing masks ($>80\%$ transfer: Macro-4 $r=0.9298, p=0.0072$; OCR$\to$DocVQA $r=0.9412, p=0.0051$; GUI sits at $95$--$100\%$ ceiling compression within Top-6).
\end{enumerate}

\Needspace{9\baselineskip}
\section{Methodology and Theoretical Analysis}\label{sec:method}

\subsection{Problem Formulation}
Consider an autoregressive VLM with $L$ Transformer layers and Grouped-Query Attention (GQA)~\cite{ainslie2023gqa} having $H_q$ query heads, $H_{\text{kv}}$ KV groups ($n_{\text{rep}} = H_q / H_{\text{kv}}$), and head dimension $d$. Let $\mathcal{V}$ denote the index set of $N_v = |\mathcal{V}|$ visual tokens in a Turn-1 prompt of length $S = N_v + N_t$, and let $\mathcal{A} \subseteq \mathcal{V}$ be a fixed set of $K_{\text{sink}} = \min(4, N_v)$ uniformly spaced spatial anchor tokens. Define the evictable visual set $\mathcal{E} = \mathcal{V} \setminus \mathcal{A}$. Our goal is to construct a static, query-agnostic binary mask $M^* \in \{0, 1\}^{L \times H_{\text{kv}}}$ with budget $\sum_{l,h} M^*_{l,h} = K$ that preserves all $N_v$ visual tokens on groups with $M^*_{l,h}=1$ and retains only $\mathcal{A}$ (plus all text tokens) on groups with $M^*_{l,h}=0$, minimizing follow-up loss across unseen queries. For GUI calibration probes, target tokens are supervised via bounding-box center coordinate cross-entropy; neither OCR word bounding boxes nor inference-time bounding boxes are required. The resulting per-image actual visual KV retention ratio is:
\begin{equation}
\rho_{\text{vis}}(K, N_v) = \frac{K \cdot N_v + (L H_{\text{kv}} - K)\cdot \min(K_{\text{sink}}, N_v)}{L H_{\text{kv}} \cdot N_v}.
\label{eq:ratio}
\end{equation}

\subsection{Softmax Saturation Local Identity and GQA Group-Level Boundary}\label{sec:sat}
Following first-order head sensitivity~\cite{michel2019sixteen}, consider a multiplicative pre-softmax gate $g\in(0,1]$ applied to unnormalized attention weights on $\mathcal{E}$ (adding $\log g$ to logits in $\mathcal{E}$). For fixed local logits and value vectors at a single query head and token position:

\Needspace{11\baselineskip}
\begin{theorem}[Single-Query Softmax Saturation Attenuation]\label{thm:sat}
For a single query head at position $t$ with pre-softmax logits $z_j$, standard attention probabilities $p_j = \exp(z_j)/\sum_k \exp(z_k)$, and value vectors $v_j \in \mathbb{R}^d$, define the evictable visual attention mass $m = \sum_{j \in \mathcal{E}} p_j \in (0, 1)$, conditional evictable value $\bar{v}_{\mathcal{E}} = \frac{1}{m}\sum_{j \in \mathcal{E}} p_j v_j$, and retained-context value $\bar{v}_{\bar{\mathcal{E}}} = \frac{1}{1-m}\sum_{j \notin \mathcal{E}} p_j v_j$. Under pre-softmax gating $p_j(g) \propto g^{\mathbb{I}[j\in\mathcal{E}]} \exp(z_j)$, the output $o_{\text{pre}}(g) = \sum_j p_j(g) v_j$ satisfies:
\begin{equation}
\left.\frac{\partial o_{\text{pre}}(g)}{\partial g}\right|_{g=1} = m(1 - m)\left(\bar{v}_{\mathcal{E}} - \bar{v}_{\bar{\mathcal{E}}}\right).
\label{eq:presat}
\end{equation}
For bounded values, as a visual head focuses strongly on evictable patches ($m \to 1$), its local pre-softmax sensitivity vanishes at rate $(1-m) \to 0$.
\end{theorem}

\begin{proof}
Write $Z(g) = \sum_{j \notin \mathcal{E}} e^{z_j} + g \sum_{j \in \mathcal{E}} e^{z_j} = Z(1)\bigl((1-m) + g m\bigr)$. Then $p_j(g) = \frac{g p_j}{1 - m + gm}$ for $j\in\mathcal{E}$ and $\frac{p_j}{1-m+gm}$ for $j\notin\mathcal{E}$. Differentiating at $g=1$ gives $\partial p_j/\partial g|_{1} = p_j(1-m)$ on $\mathcal{E}$ and $-p_j m$ on $\bar{\mathcal{E}}$; summing against $v_j$ yields $(1-m) m \bar{v}_{\mathcal{E}} - m(1-m)\bar{v}_{\bar{\mathcal{E}}} = m(1-m)(\bar{v}_{\mathcal{E}} - \bar{v}_{\bar{\mathcal{E}}})$.
\end{proof}

As an analytical extreme illustration, at $m=0.92$ the scalar factor $m(1-m)=0.0736$ retains only $8\%$ of the unattenuated coefficient $m$. Following \textsc{DuoAttention}~\cite{xiao2025duoattention}, we instead interpolate two separately normalized attention outputs, where the restricted branch removes only $\mathcal{E}$ for post-Turn-1 queries ($t \ge t_{\text{ans1}}$) while preserving Turn-1 prefill ($t < t_{\text{ans1}}$), text-to-text edges, and anchors $\mathcal{A}$:
\begin{equation}
o_{\text{post}}(\alpha) = (1 - \alpha)\, o_{\text{evict}} + \alpha\, o_{\text{full}}, \qquad \alpha \in [0, 1].
\label{eq:postinterp}
\end{equation}

\begin{proposition}[Unattenuated Single-Query Sensitivity and GQA Group-Sum Identity]\label{prop:post}
For~\eqref{eq:postinterp}, the single-query derivative is constant in $\alpha$ and equals the exact finite eviction perturbation $\partial o_{\text{post}}/\partial \alpha = o_{\text{full}} - o_{\text{evict}} = m(\bar{v}_{\mathcal{E}} - \bar{v}_{\bar{\mathcal{E}}})$, removing the $(1-m)$ factor. Across a GQA KV group $g$ shared by $n_{\text{rep}}$ query heads and answer positions $r$, defining per-query-token inner products $u_r = \langle \partial \mathcal{L}/\partial o_r,\; m_r(\bar{v}_{\mathcal{E},r}-\bar{v}_{\bar{\mathcal{E}},r})\rangle$, the exact group-level derivatives satisfy:
\begin{equation}
g_{\text{post}} = \sum_{r} u_r, \qquad g_{\text{pre}} = \sum_{r} (1 - m_r)\, u_r.
\label{eq:gqasum}
\end{equation}
\end{proposition}

\begin{figure}[t]
\centering
\includegraphics[width=\textwidth]{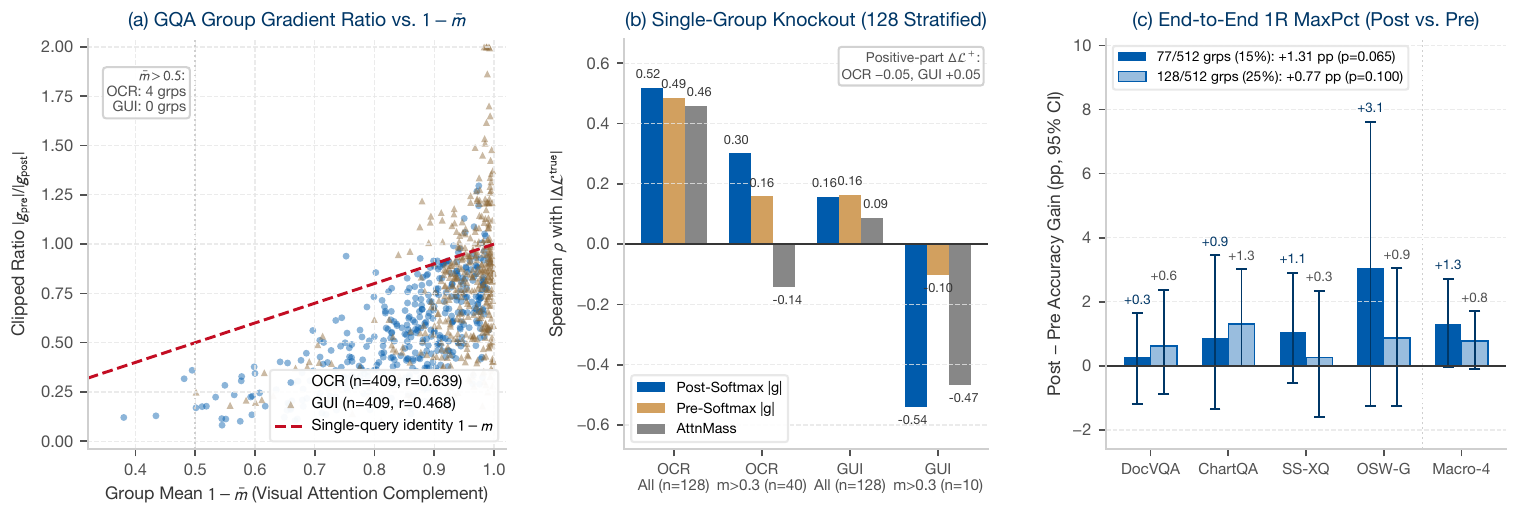}
\caption{\textbf{Empirical audit of GQA Softmax saturation on \textsc{Qwen3-VL-32B}.} (a)~Across $409$ active GQA groups, empirical gradient ratio $|g_{\text{pre}}|/|g_{\text{post}}|$ tracks $1-\bar{m}$ with dispersion explained by~\eqref{eq:gqasum} ($4$ OCR and $0$ GUI groups have $\bar{m}>0.5$). (b)~True single-group finite knockout ($128$ stratified groups): post-softmax improves magnitude ranking on OCR (especially $\bar{m}>0.3$), while GUI and positive-part correlations reveal nonlinear limits of local linear approximations. (c)~End-to-end 1-round MaxPct Post minus Pre across all four benchmarks ($10{,}000$-draw paired cluster bootstrap 95\% CIs).}
\label{fig:sat}
\end{figure}

\textbf{Theoretical and Empirical Boundaries.} Equation~\eqref{eq:gqasum} clarifies an important boundary: because $(1-m_r)$ weights each query head and token inside the sum, the group mean $\bar{m}$ does \emph{not} factor out cleanly, and sign cancellation across $u_r$ plus nonlinear downstream layers cause the empirical ratio $|g_{\text{pre}}|/|g_{\text{post}}|$ to deviate from $1-\bar{m}$. Fig.~\ref{fig:sat} audits every link of this mechanism honestly on \textsc{Qwen3-VL-32B-Instruct}:
\begin{itemize}
\item \emph{Group-level attenuation (Fig.~\ref{fig:sat}(a)).} Across $409$ active GQA groups, $|g_{\text{pre}}|/|g_{\text{post}}|$ correlates positively with $1-\bar{m}$ on both OCR ($r=0.640$, $\rho=0.654$) and GUI ($r=0.468$, $\rho=0.422$), with $4$ OCR groups and $0$ GUI groups exceeding $\bar{m}>0.5$ (mean ratio $0.232$ on those $4$ OCR groups).
\item \emph{Single-group finite knockout (Fig.~\ref{fig:sat}(b)).} Across $128$ stratified groups, post-softmax gradients predict true single-group $|\Delta\mathcal{L}|$ better than pre-softmax on OCR ($\rho=0.518$ vs.\ $0.486$; rising to $0.302$ vs.\ $0.159$ at $\bar{m}>0.3$), whereas on GUI both are weak ($0.157$ vs.\ $0.162$; $-0.539$ vs.\ $-0.103$ on the $n=10$ slice with $\bar{m}>0.3$) and positive-part correlations sit near zero ($\rho=-0.053/+0.053$).
\item \emph{End-to-end impact (Fig.~\ref{fig:sat}(c)).} Under identical one-round MaxPct scoring on $32$B, post-softmax outperforms pre-softmax across all four tasks at both $15\%$ ($+1.31\pp$, 95\% CI $[-0.05, +2.72]$, $p=0.065$) and $25\%$ ($+0.77\pp$, $[-0.10, +1.70]$, $p=0.100$)---directionally consistent though statistically marginal on $32$B. On smaller non-Qwen \textsc{InternVL3.5-4B} (DocVQA-150), however, switching from pre-softmax to post-softmax recovers $+21.5\pp$ ($53.0\% \to 74.5\%$), and per-layer residual-gradient normalization recovers $+28.8\pp$ total ($81.8\%$ vs.\ $83.4\%$ Full KV).
\end{itemize}

\subsection{Calibration Objective and Fixed-Budget Binarization Cost}\label{sec:binarization}
Softmax saturation alone does not explain why post-softmax hidden-state MSE distillation (\textsc{Duo-Visual}) collapses at tight $15\%$ budgets ($39.64$ vs.\ $81.42$ for \baton{} on $32$B), since \textsc{DuoAttention} already uses post-softmax interpolation. To understand how a continuous calibration gate vector $a \in [0,1]^{N}$ behaves when hard-projected onto a fixed deployment budget $b_K = \mathrm{TopK}(a) \in \{0,1\}^N$ ($\|b_K\|_1 = K$), we define the \emph{deployment binarization cost}:
\begin{equation}
R(a) \;\triangleq\; L\bigl(\mathrm{TopK}(a)\bigr) - L(a) \quad \Longrightarrow \quad \Delta L_{\text{hard}} \;=\; \Delta L_{\text{soft}} + \Delta R,
\label{eq:bincost}
\end{equation}
where $L(\cdot)$ is evaluation Turn-2 answer cross-entropy and $\Delta$ denotes MSE-trained minus CE-trained endpoints.

\begin{figure}[t]
\centering
\includegraphics[width=\textwidth]{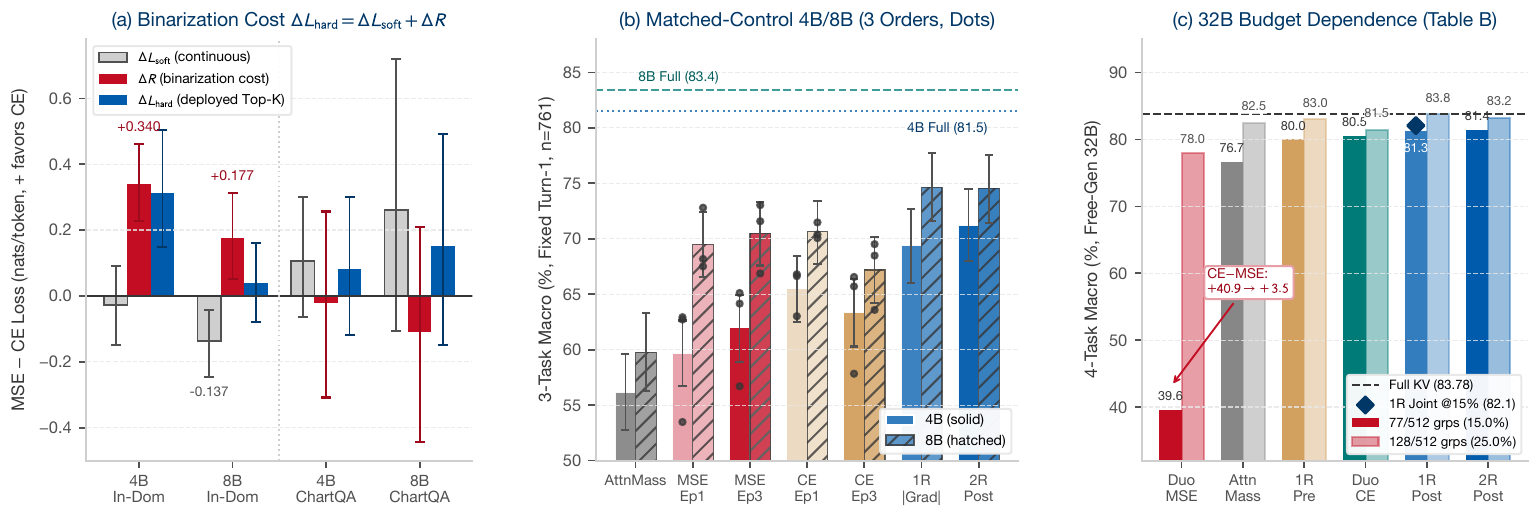}
\caption{\textbf{Deployment binarization cost and budget-dependent selection.} (a)~Matched-control $4$B/$8$B fixed-Turn-1 decomposition~\eqref{eq:bincost} at Epoch~1 (MSE minus CE, positive favors CE): hard Top-$K$ projection imposes $+0.340$ / $+0.177$ nats/tok extra in-domain error on MSE, offsetting $8$B's continuous MSE edge; out-of-domain ChartQA is inconclusive. (b)~Three-order generation averages on the $761$-item fixed-Turn-1 panel: one-round gradient scoring (\textsc{1R $|$Grad$|$}) and \textsc{2R Post} outperform iterative CE/MSE across all orders. (c)~Separate $32$B free-generation four-task benchmark ($77$ vs.\ $128$ groups) showing strong budget dependence (Table~\ref{tab:ladder}).}
\label{fig:bincost}
\end{figure}

To isolate supervision objective from optimizer confounds, we run a strictly matched diagnostic on \textsc{Qwen3-VL-4B} and \textsc{8B} ($N=288$ KV groups, budget $K=43$) holding initialization ($43/288$), per-step gate sum ($43$), projected Adam ($\text{lr}=0.05$), two-turn equal weighting, and three calibration orders fixed, evaluating on a \emph{fixed-Turn-1 three-task diagnostic panel} ($369$ ScreenSpot + $200$ DocVQA + $192$ ChartQA $=761$ items; kept strictly separate from the free-generation $32$B four-task benchmark). Fig.~\ref{fig:bincost} summarizes three verified findings:
\begin{enumerate}
\item \textbf{In-domain binarization penalty of MSE (Fig.~\ref{fig:bincost}(a)).} After Epoch~1 on in-domain images (ScreenSpot + DocVQA), hard projection penalizes MSE significantly more than CE across all three orders: $\Delta R = +0.340\;[+0.227, +0.462]$ nats/token on $4$B and $+0.177\;[+0.051, +0.313]$ on $8$B. On $8$B, the continuous MSE solution is initially better ($\Delta L_{\text{soft}}=-0.137\;[-0.245, -0.042]$), yet hard Top-$K$ binarization completely offsets this advantage ($\Delta L_{\text{hard}}=+0.040$). Out-of-domain ChartQA intervals are wide and inconclusive ($-0.023$ / $-0.110$).
\item \textbf{Epoch interaction vs.\ one-round gradient scoring (Fig.~\ref{fig:bincost}(b)).} From Epoch~1 to Epoch~3 across all $761$ items and $3$ orders, the relative `CE $-$ MSE` generation gap narrows by $-4.40\pp\;[-6.52, -2.29]$ ($4$B) and $-4.44\pp\;[-6.45, -2.52]$ ($8$B), while CE's own Epoch $3-1$ change on the $569$ held-out items under two new orders spans zero ($+0.87\pp$ / $+0.06\pp$), ruling out a universal CE overfitting law. Crucially, parameter-free one-round absolute gradient scoring (\textsc{1R $|$Grad$|$}) and two-round \textsc{2R Post} consistently outperform iterative \textsc{CE Ep3} across all three orders by $+6.05$--$7.86\pp$ ($4$B) and $+7.31$--$7.46\pp$ ($8$B, $p<0.001$).
\item \textbf{Budget-dependent collapse on $32$B (Fig.~\ref{fig:bincost}(c)).} On $32$B free generation, the gap between iterative CE and MSE shrinks from $+40.88\pp$ at $K=77$ to $+3.50\pp$ at $K=128$ (DiD $+37.38\pp\;[+34.30,+40.52]$, $p=0.0001$); because the two $32$B optimizers also differ in initialization, $\ell_1$ penalty, and epochs, we analyze their exact $\ell_1$ projection-distance gap ($\ge 50.29$ at $K=77$, guaranteed positive for $K<104.5$) together with the exact per-token KL decomposition and truncation bounds in Appendix~\ref{app:theory}.
\end{enumerate}

\subsection{Calibration Algorithm and Static Two-Bucket Serving}\label{sec:alg}
Guided by Sections~\ref{sec:sat}--\ref{sec:binarization}, \baton{} replaces iterative gate optimization with direct post-softmax answer cross-entropy gradient scoring (Algorithm~\ref{alg:baton}):
\begin{enumerate}
\item \textbf{One-Round Post-Softmax Gradient Scoring (Primary).} Using $N_c=24$ two-turn GUI grounding pairs and $N_c=24$ two-turn DocVQA pairs (strictly disjoint from all test splits; as few as $N_c=4$ suffices, Section~\ref{sec:stab}), we run gradient-checkpointed teacher forcing over $[I, Q_1, A_1, Q_2, A_2]$ at $\alpha = \mathbf{1}$ with $\mathcal{L}_{\text{cal}} = \frac{1}{2}(\mathrm{CE}(A_1) + \mathrm{CE}(A_2))$ and accumulate $s^{(d)}_{l,h} = \frac{1}{N_c}\sum_i |\partial \mathcal{L}^{(i)}_{\text{cal}}/\partial \alpha_{l,h}|$ at GQA KV-group granularity ($H_{\text{kv}}$). To balance GUI coordinate CE and OCR text CE across distinct depth bands, we convert each domain to percentile ranks $r^{(d)}_{l,h} \in [0, 1]$ and fuse via elementwise maximum:
\begin{equation}
\tilde{s}_{l,h} = \max\bigl(r^{(\text{GUI})}_{l,h},\, r^{(\text{OCR})}_{l,h}\bigr).
\label{eq:maxfuse}
\end{equation}
We also evaluate single-pass joint-domain gradient aggregation (\textsc{1R Joint}) in Section~\ref{sec:abl}.
\item \textbf{Optional Two-Round Rescoring (Reference).} To test whether pruning low-importance groups exposes backup heads, an optional second pass clamps the bottom $30\%$ groups to $\alpha_{l,h}\leftarrow 0$, recomputes post-softmax gradients over the remaining $70\%$, fuses via~\eqref{eq:maxfuse}, and freezes $\mathrm{TopK}(\tilde{s}^{(2)}, K)$. Because our controlled $32$B ablation (Table~\ref{tab:ladder}) shows one-round MaxPct matches or slightly exceeds two-round rescoring ($83.75$ vs.\ $83.23$ at $25\%$; $81.31$ vs.\ $81.42$ at $15\%$), we designate \textbf{1-Round Post-Softmax} as the recommended primary algorithm while retaining the \textbf{2-Round MaxPct} reference mask across our full $17$-benchmark archive and transplantation audit.
\item \textbf{Zero-Gradient Fast Surrogate (\textsc{AttnMass}).} For backpropagation-free deployment ($18.5\,$s on $32$B), we also benchmark ranking groups by mean evictable visual attention mass $\bar{m}_{l,h}$ over $t \ge t_{\text{ans1}}$.
\end{enumerate}

\begin{algorithm}[t]
\caption{\baton{}: Offline Post-Softmax Group Calibration \& Static-Bucket Serving}
\label{alg:baton}
\small
\begin{algorithmic}[1]
\REQUIRE Pretrained VLM ($L$ layers, $H_{\text{kv}}$ KV groups), calibration sets $\mathcal{D}_{\text{GUI}}, \mathcal{D}_{\text{OCR}}$ ($N_c$ two-turn samples each), target group budget $K$, anchor count $K_{\text{sink}}=4$.
\STATE \textbf{\color{BatonBlue}Phase 1: One-Time Offline Calibration (Zero Weight Updates)}
\STATE \textbf{Primary (1-Round):} Set $\alpha = \mathbf{1}_{L\times H_{\text{kv}}}$; compute $s^{(1,\text{GUI})}, s^{(1,\text{OCR})}$ via post-softmax interpolation~\eqref{eq:postinterp} with gradient checkpointing; fuse $\tilde{s}^{(1)} = \max(\mathrm{rank}(s^{(1,\text{GUI})}), \mathrm{rank}(s^{(1,\text{OCR})}))$.
\STATE \textbf{Optional Reference (2-Round):} Let $\mathcal{R}_1$ be Top-$70\%$ groups under $\tilde{s}^{(1)}$; clamp $\alpha_{l,h}\leftarrow 0$ for $(l,h)\notin\mathcal{R}_1$; recompute $s^{(2,\text{GUI})}, s^{(2,\text{OCR})}$ and fuse $\tilde{s}^{(2)}$ on $\mathcal{R}_1$.
\STATE Freeze static binary mask $M^* \leftarrow \mathrm{TopK}(\tilde{s}, K) \in \{0,1\}^{L\times H_{\text{kv}}}$.
\STATE \textbf{\color{BatonBlue}Phase 2: Static Multi-Turn Inference (0 ms Online Head Scoring)}
\STATE Compile static per-layer bucket plan ($\le 2$ buckets/layer: $M^*=0$ anchor group and $M^*=1$ full-FOV group) + inverse head permutation $\pi_l^{-1}$.
\STATE \textbf{Turn-1 Prefill ($[I, Q_1]$, length $S = N_v + N_t$):} Precompute static keep indices $\mathcal{I}_{\text{sink}} = \mathrm{sort}(\mathcal{T} \cup \mathcal{A})$ of length $N_t + K_{\text{sink}}$. For each layer $l$, run standard causal FlashAttention, keep full $(K_l, V_l)$ on $M^*_l=1$ groups, and slice $(K_l, V_l)[:,:,\mathcal{I}_{\text{sink}}]$ on $M^*_l=0$ groups (optional physical \textsc{INT8} quantize). Record logical cursor $L_{\text{pos}} \leftarrow S$ and RoPE offset $\Delta_{\text{rope}}$.
\STATE \textbf{Turn-$t$ Follow-Up / Decode (query length $q_l$):} Apply 3D M-RoPE at logical positions $[L_{\text{pos}}, L_{\text{pos}}+q_l) + \Delta_{\text{rope}}$; append new KV per bucket; execute bucketed GQA-SDPA; restore head order via $\pi_l^{-1}$; update $L_{\text{pos}} \leftarrow L_{\text{pos}} + q_l$.
\end{algorithmic}
\end{algorithm}

\textbf{Static Bucket Engine and Orthogonal Physical INT8 Storage.} Online inference compiles $M^*$ into \textbf{at most two uniform KV sequence lengths per layer} ($N_v + N_t$ for $M^*=1$ and $4 + N_t$ for $M^*=0$). On \textsc{Qwen3-VL-32B} at $25\%$, $39\%$ of layers are all-pruned ($1$ bucket) and $61\%$ are mixed ($2$ buckets), averaging \textbf{$1.61$ buckets/layer} versus \textbf{$5.75$ buckets/layer} for continuous \textsc{SparseMM}. Logical positions are tracked independently of physical cache length to preserve rotary embeddings~\cite{su2024roformer} and multimodal 3D M-RoPE~\cite{wang2024qwen2vl}. Every bucketed $(K,V)$ tensor composes orthogonally with symmetric per-token per-head physical \textsc{INT8} quantization along $d$ ($8 + 16/128 = 8.125$ bits/element including FP16 scales, yielding up to $16/(8.125\,\rho_{\text{vis}}) \to 7.88\times$ visual KV reduction at $25\%$ groups as $N_v$ grows). Exact two-block log-sum-exp (LSE) chunked streaming attention for long-stream evaluation is detailed in Appendix~\ref{app:theory}.

\section{Main Experimental Results and Controlled Ablations}\label{sec:exp}

\subsection{Experimental Setup and Baseline Adaptations}
\textbf{Models and Benchmarks.} We evaluate eight VLMs spanning $3$B to $32$B parameters across four architectural families: \textsc{Qwen3-VL-32B-Instruct}, \textsc{Qwen3-VL-8B-Instruct}, \textsc{Qwen3-VL-4B-Instruct}, \textsc{Qwen3-VL-4B-Thinking}~\cite{qwen3vl2025}, \textsc{Qwen2.5-VL-3B-Instruct}~\cite{bai2025qwen25vl}, \textsc{InternVL3.5-4B/8B}~\cite{wang2025internvl35}, and hybrid linear+full attention \href{https://huggingface.co/Qwen/Qwen3.5-9B}{\textsc{Qwen3.5-9B}} (combining Gated DeltaNet~\cite{yang2025gateddeltanet} with full softmax attention). Default calibration uses $24$ GUI + $24$ \textsc{DocVQA}~\cite{mathew2021docvqa} two-turn pairs per model, scoring rule, and budget, frozen across all downstream tasks except in explicit stability ablations. Evaluation suites draw on \textsc{DocVQA}, \textsc{ChartQA}~\cite{masry2022chartqa}, \textsc{ScreenSpot}~\cite{cheng2024seeclick}, \textsc{OSWorld-G}~\cite{xie2025osworldg}, \textsc{ScreenSpot-Pro}~\cite{li2025screenspotpro}, \textsc{RefCOCO+}~\cite{yu2016refcoco}, \textsc{GQA}~\cite{hudson2019gqa}, \textsc{TextVQA}~\cite{singh2019textvqa}, \textsc{POPE}~\cite{li2023pope}, \textsc{MMBench}~\cite{liu2024mmbench}, \textsc{Video-MME}~\cite{fu2025videomme}, \textsc{TempCompass}~\cite{liu2024tempcompass}, \textsc{MiniWoB}/\textsc{MiniWoB++}~\cite{shi2017miniwob,liu2018miniwobpp}, \textsc{AndroidControl}~\cite{li2024androidcontrol}, and \textsc{Mind2Web}~\cite{deng2023mind2web}.

\textbf{Peer-Reviewed Baselines.} All table entries use our unified implementations with $100\%$ text KV intact and matched visual KV payloads per dataset:
\begin{itemize}
\item \textsc{Task-KV}~\cite{he2026taskkv} (TPAMI'26): visual adaptation implementing Eqs.~(12)--(17) of~\cite{he2026taskkv}---computing per-layer semantic outlier distance, retaining heterogeneous and center heads at full visual budget, and allocating depth-weighted low-budget caches elsewhere---plus a tuned \emph{More-Middle} depth variant (earlier outlier-only ablations appear in Appendix~\ref{app:abl}).
\item \textsc{KVzip}~\cite{kim2025kvzip} (NeurIPS'25 Oral): generates up to $24$ image-description tokens before $Q_1$, scores visual positions by maximum reconstruction attention, and discards the temporary tokens before $Q_1$.
\item \textsc{Ada-KV}~\cite{feng2025adakv} (NeurIPS'25): adaptive per-head allocation from observation-window attention with a per-head minimum floor.
\item \textsc{SparseMM}~\cite{wang2025sparsemm} (ICCV'25): profiled on the official $1{,}000$-image \textsc{SynthDoG} OCR-box corpus ($4{,}593\,$s on $32$B; Spearman $r=0.9640$ and $90.62\%$ top-$25\%$ overlap against our earlier $80$-page \textsc{FUNSD}~\cite{jaume2019funsd} calibration archived in Appendix~\ref{app:abl}), followed by continuous per-head SnapKV eviction.
\item \textsc{DuoAttention}~\cite{xiao2025duoattention} (ICLR'25): post-softmax gate optimization via hidden-state MSE with $\ell_1$ penalty on $24$ synthetic text passkeys (\textsc{Duo-Text}) or the exact same $48$ visual calibration images (\textsc{Duo-Visual MSE}), plus an answer-CE variant (\textsc{Duo-Visual CE}, $\alpha_0=0.5, \lambda_1=1.0$, $3$ epochs).
\end{itemize}
Contemporaneous preprints---\textsc{TailKeep}~\cite{pavlidis2026tailkeep} and our task-/budget-adapted implementation of Cai et al.~\cite{cai2026spatialxai}---are excluded from Table~\ref{tab:main32b} to keep the primary comparison $100\%$ peer-reviewed; Cai et al.\ is analyzed in controlled $3\times 2$ factor decoupling (Section~\ref{sec:abl}), and \textsc{TailKeep} is reported in Appendix~\ref{app:abl}.

\textbf{Statistical Inference.} Because multiple follow-ups share an image, page, or desktop, naive i.i.d.\ intervals understate variance. For all primary and exploratory contrasts (Appendix~\ref{app:stats}), we compute \emph{synchronized four-task paired clustered bootstrap} $95\%$ confidence intervals ($10{,}000$ resamples clustered by image/page/desktop), two-sided cluster sign-flip permutation $p$-values, and four-policy difference-in-differences (DiD) interaction CIs.

\subsection{32B Main Results Against Peer-Reviewed Strong Baselines}
\begin{figure}[t]
\centering
\includegraphics[width=\textwidth]{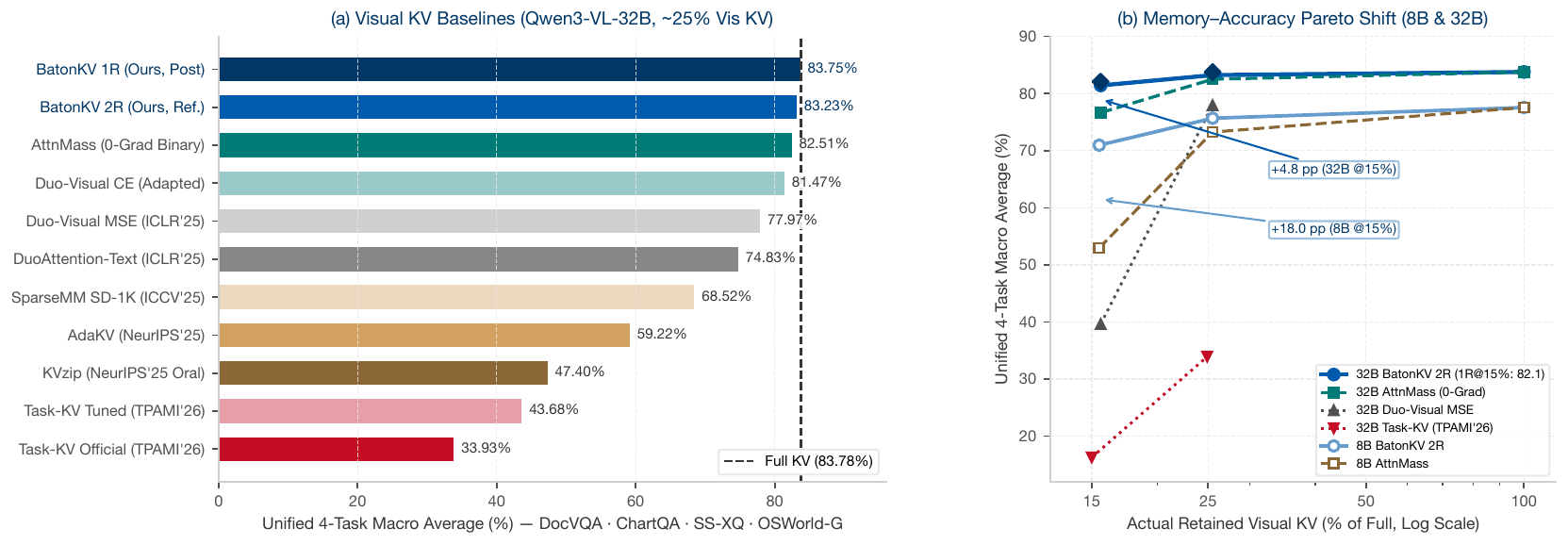}
\caption{\textbf{32B baseline comparison and 8B/32B memory--accuracy Pareto frontier.} (a)~Unified four-task Macro-4 at $\sim 25\%$ visual KV across peer-reviewed baselines including official SynthDoG-$1{,}000$ \textsc{SparseMM} and \textsc{Task-KV} (TPAMI'26). (b)~Actual retained visual KV vs.\ Macro-4 across \textsc{Qwen3-VL-8B} and \textsc{Qwen3-VL-32B}: tightening from $25\%$ to $15\%$ exposes large head-selection gains over our fast zero-gradient variant \baton{}-AttnMass ($+18.0\pp$ on $8$B, $+4.8\pp$ on $32$B, both $p=0.0001$).}
\label{fig:main32b}
\end{figure}

Table~\ref{tab:main32b} and Fig.~\ref{fig:main32b} report unified four-task unseen-query follow-up results on \textsc{Qwen3-VL-32B-Instruct} across \textsc{DocVQA-200} ($368$ follow-ups), \textsc{ChartQA-200}, \textsc{ScreenSpot-369} ($543$ follow-ups / $381$ XQ), and \textsc{OSWorld-G MT} ($125$ desktops / $229$ all follow-ups) at both $25\%$ ($128/512$) and $15\%$ ($77/512$) full-FOV group budgets.

\begin{table}[t]
\centering
\caption{\textbf{Main 32B Comparison Against Peer-Reviewed Visual KV Baselines (\textsc{Qwen3-VL-32B-Instruct}).} All baselines are peer-reviewed methods evaluated under identical unseen-query follow-up rules with $100\%$ text KV intact. Selection latency (\emph{Sel.}) is measured on DocVQA-200. Full-FOV group fraction ($128/512=25.00\%$; $77/512=15.04\%$) is reported separately from actual per-task visual KV ratio $\rho_{\text{vis}}$ (including anchors). \textbf{Macro-4} is the unified equal-weight average of DocVQA FU ANLS ($\times 100$), ChartQA FU Acc, ScreenSpot-369 XQ Acc, and OSWorld-G All-FU Acc. \textsc{1R MaxPct}, \textsc{2R (Ref.)}, and \textsc{1R Joint} are distinct scoring variants reported without cross-budget stitching.}
\label{tab:main32b}
\small
\setlength{\tabcolsep}{5.0pt}
\renewcommand{\arraystretch}{1.14}
\resizebox{\textwidth}{!}{%
\begin{tabular}{@{}ll r c c cc c r@{}}
\toprule
\hdrrow
\textbf{Method} & \textbf{Venue / Variant} & \textbf{Sel.\ (ms)} & \textbf{DocVQA} & \textbf{ChartQA} & \multicolumn{2}{c}{\textbf{ScreenSpot-369}} & \textbf{OSWorld-G} & \textbf{Macro-4} \\
\cmidrule(lr){6-7}
& & (Doc) & FU ANLS & FU Acc & FU & XQ & All FU & Avg \\
\midrule
\subhdr{9}{Full-Cache Reference ($512/512$ groups; $\rho_{\text{vis}}=100.0\%$)} \\
Full KV (Reference) & Uncompressed BF16 baseline & $0.0$ & 95.62 & 87.83 & 87.85 & 87.93 & 63.76 & 83.78 \\
\midrule
\subhdr{9}{25\% Full-FOV Groups ($128/512$; actual $\rho_{\text{vis}}=25.46\%$ Doc / $25.93\%$ SS / $25.33\%$ OSW; Task-KV $24.9\%$)} \\
Task-KV Official~\cite{he2026taskkv} & TPAMI'26 (visual adapt Eqs.~12--17) & $80.3$ & 44.19 & 46.96 & 26.89 & 26.25 & 18.34 & 33.94 \\
Task-KV Tuned~\cite{he2026taskkv} & TPAMI'26 (More-Middle depth) & $83.0$ & 56.09 & 61.74 & 34.99 & 33.33 & 23.58 & 43.68 \\
KVzip~\cite{kim2025kvzip} & NeurIPS'25 Oral (24-tok desc.) & $1384.4$ & 72.12 & 70.00 & 35.91 & 35.70 & 11.79 & 47.40 \\
Ada-KV~\cite{feng2025adakv} & NeurIPS'25 (adaptive per-head) & $38.1$ & 82.89 & 78.26 & 50.09 & 46.46 & 29.26 & 59.22 \\
SparseMM~\cite{wang2025sparsemm} & ICCV'25 (official SynthDoG-1K) & online & 94.36 & 86.52 & 58.01 & 56.96 & 36.24 & 68.52 \\
DuoAttention-Text~\cite{xiao2025duoattention} & ICLR'25 (text passkey MSE) & $0.0$ & 92.75 & 84.35 & 79.56 & 79.00 & 43.23 & 74.83 \\
Duo-Visual MSE~\cite{xiao2025duoattention} & ICLR'25 (same $48$ imgs MSE) & $0.0$ & 93.07 & 85.22 & 82.87 & 82.94 & 50.66 & 77.97 \\
Duo-Visual CE & Adapted (same $48$ imgs Ans.\ CE) & $0.0$ & 95.09 & 84.78 & 87.11 & 87.93 & 58.08 & 81.47 \\
\baton{}-AttnMass & Ours (0-grad forward binary) & $0.0$ & 94.13 & 86.52 & 86.92 & 87.40 & 62.01 & 82.51 \\
\ourrow \textbf{\baton{} 2R (Ref.)} & \textbf{Post-softmax 2-round MaxPct} & \textbf{0.0} & \textbf{95.42} & 87.83 & 87.11 & 87.66 & 62.01 & 83.23 \\
\ourrow \textbf{\baton{} 1R (Primary)} & \textbf{Post-softmax 1-round MaxPct} & \textbf{0.0} & 94.97 & \textbf{88.26} & \textbf{87.66} & \textbf{88.45} & \textbf{63.32} & \textbf{83.75} \\
\midrule
\subhdr{9}{15\% Tight Full-FOV Groups ($77/512=15.04\%$; actual $\rho_{\text{vis}}=15.56\%$ Doc / $16.09\%$ SS / $15.41\%$ OSW; Task-KV $14.9\%$)} \\
Task-KV Official~\cite{he2026taskkv} & TPAMI'26 (visual adapt Eqs.~12--17) & $74.8$ & 16.70 & 31.30 & 11.60 & 12.34 & 4.80 & 16.29 \\
DuoAttention-Text~\cite{xiao2025duoattention} & ICLR'25 (text passkey MSE) & $0.0$ & 50.41 & 54.35 & 19.15 & 18.90 & 3.93 & 31.90 \\
Duo-Visual MSE~\cite{xiao2025duoattention} & ICLR'25 (same $48$ imgs MSE) & $0.0$ & 45.15 & 61.30 & 37.20 & 37.27 & 14.85 & 39.64 \\
SparseMM~\cite{wang2025sparsemm} & ICCV'25 (official SynthDoG-1K) & online & 94.53 & 83.04 & 34.81 & 35.43 & 14.41 & 56.85 \\
\baton{}-AttnMass & Ours (0-grad forward binary) & $0.0$ & 89.64 & 79.57 & 83.06 & 82.41 & 55.02 & 76.66 \\
\baton{} 1R Pre & Pre-softmax 1-round MaxPct & $0.0$ & 93.42 & 85.65 & 85.82 & 86.35 & 54.59 & 80.00 \\
Duo-Visual CE & Adapted (same $48$ imgs Ans.\ CE) & $0.0$ & \textbf{94.72} & 84.35 & 87.29 & \textbf{88.45} & 54.59 & 80.53 \\
\ourrow \textbf{\baton{} 1R MaxPct} & \textbf{Post-softmax 1-round MaxPct} & \textbf{0.0} & 93.67 & 86.52 & 87.29 & 87.40 & 57.64 & 81.31 \\
\ourrow \textbf{\baton{} 2R (Ref.)} & \textbf{Post-softmax 2-round MaxPct} & \textbf{0.0} & 93.92 & 86.09 & 87.11 & 87.14 & 58.52 & 81.42 \\
\ourrow \textbf{\baton{} 1R Joint} & \textbf{Post-softmax 1-round Joint} & \textbf{0.0} & 92.85 & \textbf{86.96} & \textbf{87.66} & 88.19 & \textbf{60.26} & \textbf{82.06} \\
\bottomrule
\end{tabular}%
}
\end{table}

At $25\%$ full-FOV groups, \baton{} 2R (reference) attains $83.23$ and \baton{} 1R MaxPct (primary) attains $83.75$ Macro-4, closely tracking uncompressed Full KV ($83.78$; we note $-0.03\pp$ as close point accuracy rather than claiming statistical equivalence) with $0.0\,$ms online selection. Synchronized four-task paired bootstrap confirms substantial gains for \baton{} 2R over every peer-reviewed baseline: $+49.30\pp\;[+46.16,+52.45]$ over official \textsc{Task-KV} ($+39.54\pp$ over More-Middle), $+35.83\pp$ over \textsc{KVzip}, $+24.01\pp$ over \textsc{Ada-KV}, $+14.71\pp\;[+12.57,+16.93]$ over official SynthDoG-$1{,}000$ \textsc{SparseMM} (including $+30.71\pp$ on ScreenSpot XQ and $+25.76\pp$ on OSWorld-G; \baton{} 1R leads by $+15.23\pp$), $+8.40\pp$ over \textsc{DuoAttention-Text}, and $+5.26\pp$ over \textsc{Duo-Visual MSE} (all $p=0.0001$). Notably, profiling \textsc{SparseMM} on the official $1{,}000$-image SynthDoG corpus reproduces nearly identical head ranks to $80$-page FUNSD ($r=0.9640$, $90.62\%$ top-$25\%$ overlap), ruling out calibration mismatch as the source of its spatial collapse.

At the tight $15\%$ group budget ($77/512$), separation sharpens dramatically: \textsc{Task-KV} falls to $16.29$, \textsc{Duo-Visual MSE} collapses to $39.64$, official SynthDoG-$1{,}000$ \textsc{SparseMM} drops to $56.85$ ($+24.56\pp\;[+21.96,+27.16]$ in favor of \baton{} 2R, $p=0.0001$; even placing SynthDoG-$1{,}000$ ranks into the exact same binary $\{N_v,4\}$ layout yields $50.75$), and our zero-gradient variant \baton{}-AttnMass drops to $76.66$, whereas \baton{} sustains $81.31$ (1R MaxPct), $81.42$ (2R Ref., $+4.75\pp\;[+3.15,+6.41]$ over \baton{}-AttnMass, $p=0.0001$), and $82.06$ (1R Joint, $+5.40\pp$ over \baton{}-AttnMass, $+1.54\pp\;[+0.19,+2.97]$ over \textsc{Duo-Visual CE}, $p=0.032$).

\subsection{Controlled Factor Decoupling and Attribution Ladder}\label{sec:abl}
\begin{figure}[t]
\centering
\includegraphics[width=\textwidth]{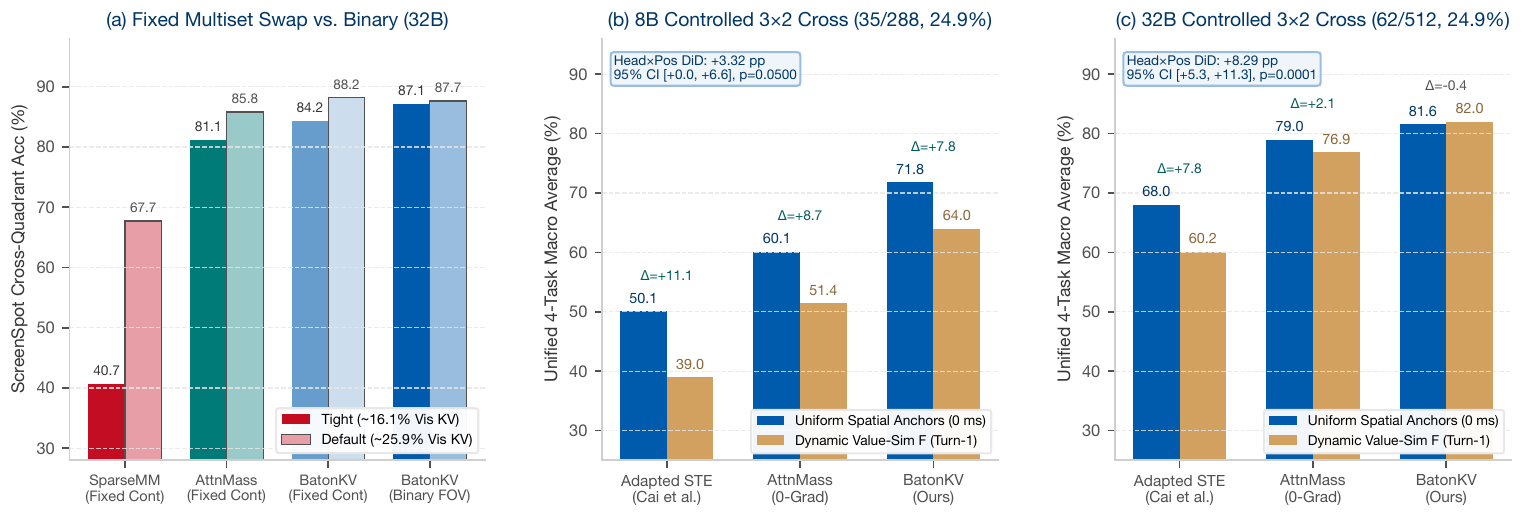}
\caption{\textbf{Controlled factor decoupling across budget shape, head ranking, and dynamic token selection.} (a)~\textsc{Qwen3-VL-32B} exact fixed-multiset rank swap (\textsc{B17}): pure head ranking accounts for $+20.5\pp$ ($25\%$) and $+43.6\pp$ ($15\%$) ScreenSpot XQ gains at identical per-head lengths, with binary $\{N_v,4\}$ adding $+2.9\pp$ at $15\%$. (b--c)~Controlled $3\times 2$ cross on \textsc{Qwen3-VL-8B} ($m=35/288$) and \textsc{Qwen3-VL-32B} ($m=62/512$) at matched $\rho_{\text{vis}}=24.9\%$ against adapted Cai et al.~\cite{cai2026spatialxai} (without MGLP): static anchors match or beat online dynamic $\mathcal{F}$ once \baton{} heads are selected.}
\label{fig:decouple}
\end{figure}

To distinguish \emph{head selection}, \emph{budget shape}, \emph{online dynamic token selection}, and \emph{calibration objective} without confounds, Fig.~\ref{fig:decouple} and Table~\ref{tab:ladder} summarize three controlled ablations (complete per-task tables appear in Appendix~\ref{app:abl}):

\begin{enumerate}
\item \textbf{Fixed-Multiset Rank Swap (Fig.~\ref{fig:decouple}(a); full $10$-row Table~\ref{tab:b17} in Appendix~\ref{app:abl}).} Locking \textsc{SparseMM}'s exact sorted multiset of $512$ per-head lengths on every image ($\rho_{\text{vis}}=0.2593$ at $25\%$; $0.1609$ at $15\%$) and permuting only head ranks isolates pure ranking: replacing \textsc{SparseMM}'s order with \baton{}-Interp boosts ScreenSpot FU by $+19.89\pp\;[+16.32,+23.54]$ at $25\%$ and $+44.01\pp\;[+39.59,+48.31]$ at $15\%$ ($p=0.0002$), and beats \textsc{AttnMass} by $+2.39\pp$ ($p=0.037$) at $15\%$. Converting the locked continuous multiset into binary $\{N_v,4\}$ full-FOV allocation adds another $+2.89\pp$ on ScreenSpot XQ at $15\%$ ($84.25\% \to 87.14\%$) while eliminating online SnapKV scoring and cutting SDPA buckets $3.6\times$ ($1.61$ vs.\ $5.75$). At $25\%$, locked continuous ($88.19\%$) and binary ($87.66\%$) are comparable, showing that binary concentration yields its largest accuracy return when budgets tighten.
\item \textbf{Controlled $3\times 2$ Cross: Head Selection vs.\ Dynamic Tokens (Fig.~\ref{fig:decouple}(b--c); full $16$/$19$-row Table~\ref{tab:b24} in Appendix~\ref{app:abl}).} Against our task- and budget-adapted implementation of contemporaneous Cai et al.~\cite{cai2026spatialxai} (Gumbel-Sigmoid STE on answer CE + online text-conditioned foreground tokens $\mathcal{F}$, without MGLP), we cross $3$ head selectors (\textsc{STE}, \textsc{AttnMass}, \baton{}) $\times$ $2$ non-full-head token policies (fixed uniform anchors vs.\ online dynamic $\mathcal{F}$) at identical group counts ($m=35/288$ on $8$B; $m=62/512$ on $32$B) and identical actual visual KV ($\rho_{\text{vis}}=24.9\%$). On uniform anchors, \baton{} heads outperform adapted STE heads by $+21.71\pp\;[+19.33,+24.17]$ on $8$B ($71.79$ vs.\ $50.08$) and $+13.59\pp\;[+11.35,+15.85]$ on $32$B ($81.57$ vs.\ $67.98$, $p=0.0001$). Under dynamic $\mathcal{F}$, the advantage widens to $+25.03\pp$ ($8$B) and $+21.87\pp$ ($32$B), giving significant Head$\times$Position DiD interactions of $+3.32\pp\;[+0.02,+6.64]$ ($p=0.050$) on $8$B and $+8.29\pp\;[+5.32,+11.27]$ ($p=0.0001$) on $32$B. Crucially, once \baton{} heads are chosen, dynamic $\mathcal{F}$ offers no benefit over zero-overhead static anchors on $32$B (Anchors$-$Dyn$\mathcal{F}$ $= -0.44\pp\;[-1.75,+0.87], p=0.519$) and hurts on $8$B ($+7.79\pp$ for anchors, $p=0.0001$). Under identical binary $\{N_v,4\}$ layouts, \baton{} surpasses STE by $+32.76\pp / +43.64\pp$ ($8$B) and $+5.44\pp / +23.88\pp$ ($32$B) at $25\% / 15\%$ (all $p=0.0001$).
\item \textbf{Attribution Ladder and Budget-Tightness Interaction (Table~\ref{tab:ladder}).} Comparing all seven scoring variants at $77$ vs.\ $128$ groups on $32$B yields three conclusions: (i)~replacing \textsc{Duo-Visual MSE} with answer CE raises Macro-4 by $+40.88\pp$ at $15\%$ vs.\ $+3.50\pp$ at $25\%$ (DiD $+37.38\pp, p=0.0001$; as noted in Section~\ref{sec:binarization}, optimizer differences on $32$B prevent attributing this gap to loss alone); (ii)~parameter-free one-round post-softmax gradient scoring outperforms iterative \textsc{Duo-Visual CE} at both budgets ($+2.28\pp, p=0.0004$ for 1R MaxPct at $25\%$; $+1.54\pp, p=0.032$ for 1R Joint at $15\%$), whereas adding a second rescoring round (\textsc{2R MaxPct} vs.\ \textsc{1R MaxPct}) produces negligible change ($+0.11\pp, p=0.825$ at $15\%$; $-0.52\pp, p=0.057$ at $25\%$); and (iii)~tightening from $25\%$ to $15\%$ creates a strongly significant budget-tightness DiD over zero-gradient \textsc{AttnMass}: $+4.04\pp\;[+2.28,+5.87]$ on $32$B ($+0.71 \to +4.75\pp$) and $+15.58\pp\;[+12.71,+18.48]$ on $8$B ($+2.43 \to +18.01\pp$, both $p=0.0001$).
\end{enumerate}

\begin{table}[t]
\centering
\caption{\textbf{32B Head-Scoring Attribution Ladder Across Tight ($77/512$, $15.04\%$) and Standard ($128/512$, $25.00\%$) Budgets.} All entries evaluate identical $\{N_v, 4\}$ binary layouts on the unified four-task Macro-4 benchmark with $10{,}000$-draw synchronized paired cluster bootstrap intervals. One-round \textsc{1R MaxPct} and \textsc{1R Joint} are reported as separate aggregation variants.}
\label{tab:ladder}
\small
\setlength{\tabcolsep}{6.0pt}
\renewcommand{\arraystretch}{1.12}
\resizebox{\textwidth}{!}{%
\begin{tabular}{@{}l cc cc l@{}}
\toprule
\hdrrow
\textbf{Scoring Variant (Binary $\{N_v,4\}$)} & \multicolumn{2}{c}{\textbf{15\% ($77/512$ groups)}} & \multicolumn{2}{c}{\textbf{25\% ($128/512$ groups)}} & \textbf{Key Paired Contrast (Macro-4, 95\% CI)} \\
\cmidrule(lr){2-3}\cmidrule(lr){4-5}
& Macro-4 & OSW-FU & Macro-4 & OSW-FU & \\
\midrule
1. Duo-Visual MSE (ICLR'25) & 39.64 & 14.85 & 77.97 & 50.66 & CE$-$MSE DiD (15\%$-$25\%): $+37.38\pp\;[+34.30,+40.52]$ \\
2. Duo-Visual CE (Adapted, 3 ep.) & 80.53 & 54.59 & 81.47 & 58.08 & vs.\ MSE: $+40.88\pp$ @15\% / $+3.50\pp$ @25\% \\
3. \baton{}-AttnMass (0-Grad) & 76.66 & 55.02 & 82.51 & 62.01 & 2R$-$AttnMass DiD: $+4.04\pp\;[+2.28,+5.87], p{=}0.0001$ \\
4. 1R Pre-Softmax (MaxPct) & 80.00 & 54.59 & 82.99 & 62.45 & Post$-$Pre @15\%: $+1.31\pp\;[-0.05,+2.72], p{=}0.065$ \\
\ourrow \textbf{5. 1R Post-Softmax (MaxPct)} & 81.31 & 57.64 & \textbf{83.75} & \textbf{63.32} & vs.\ Duo-CE @25\%: $+2.28\pp\;[+1.06,+3.55], p{=}0.0004$ \\
\ourrow \textbf{6. 2R Post-Softmax (MaxPct, Ref.)} & 81.42 & 58.52 & 83.23 & 62.01 & 2R$-$1R: $+0.11\pp$ ($p{=}0.825$) / $-0.52\pp$ ($p{=}0.057$) \\
\ourrow \textbf{7. 1R Post-Softmax (Joint)} & \textbf{82.06} & \textbf{60.26} & --- & --- & vs.\ Duo-CE @15\%: $+1.54\pp\;[+0.19,+2.97], p{=}0.032$ \\
\bottomrule
\end{tabular}%
}
\end{table}

\subsection{Generalization Scope, Cross-Architecture Results, and Calibration Stability}\label{sec:stab}
\textbf{Task Scope: Fine-Grained Spatial vs.\ Coarse Natural CV and Video.} Table~\ref{tab:boundary} evaluates the frozen $32$B $25\%$ mask (zero recalibration) on seven natural-image and real-video benchmarks: \textsc{TextVQA} ($900$), \textsc{MMBench} ($900$), \textsc{POPE} ($900$), \textsc{RefCOCO+} multi-turn ($300$ images / $412$ follow-ups), \textsc{GQA} multi-turn, \textsc{Video-MME} multi-turn ($129$ videos / $16$ frames), and \textsc{TempCompass} ($300$ videos). On scene-text reading (\textsc{TextVQA}), \baton{} retains $83.96\%$ vs.\ $85.07\%$ Full KV ($90.00\%$ vs.\ $90.11\%$ on \textsc{MMBench}). On coarse object-level and global video tasks (\textsc{RefCOCO+} $-0.25\pp$, \textsc{GQA} $-0.69\pp$, \textsc{Video-MME} $-0.39\pp$ vs.\ \textsc{SparseMM}), coarse visual gist survives aggressive spatial pruning. Head-wise full-FOV caching delivers its decisive advantage whenever unseen turns re-access \emph{fine-grained coordinates, small UI icons, or dense textual details}.

\begin{table}[t]
\centering
\caption{\textbf{Generalization Scope on Natural CV and Video Benchmarks (32B, $25\%$ Visual KV, Zero Recalibration).} \baton{} preserves dense scene text (\textsc{TextVQA}) and general perception while sitting within $\pm 0.7\pp$ of \textsc{SparseMM} on coarse semantic/video follow-ups. Supplementary \textsc{TailKeep} numbers appear in Appendix~\ref{app:abl}.}
\label{tab:boundary}
\small
\setlength{\tabcolsep}{7pt}
\renewcommand{\arraystretch}{1.13}
\begin{tabular}{@{}l c c c c@{}}
\toprule
\hdrrow
\textbf{Benchmark} & \textbf{Full KV} & \textbf{\baton{} 2R} & \textbf{\baton{}-AttnMass} & \textbf{SparseMM-BBox} \\
\midrule
TextVQA Prefix ($900$) & 85.07 & \textbf{83.96} & 83.26 & --- \\
MMBench Prefix ($900$) & 90.11 & \textbf{90.00} & 89.44 & --- \\
POPE Prefix ($900$) & 88.11 & \textbf{87.33} & 87.22 & --- \\
RefCOCO+ Multi-Turn FU ($412$) & 92.23 & 90.53 & \textbf{91.50} & 90.78 \\
GQA Multi-Turn FU & 60.28 & 59.24 & 59.24 & \textbf{59.93} \\
Video-MME Multi-Turn FU ($258$) & 61.63 & 60.08 & \textbf{61.63} & 60.47 \\
TempCompass Prefix ($300$) & 77.67 & 74.33 & \textbf{74.67} & --- \\
\bottomrule
\end{tabular}
\end{table}

\textbf{Cross-Architecture Generalization.} Table~\ref{tab:crossarch} evaluates non-Qwen \textsc{InternVL3.5-8B} ($35\%$ visual KV) and exploratory hybrid linear+full attention \textsc{Qwen3.5-9B}. On \textsc{InternVL3.5-8B}, \baton{} Split~A outperforms \textsc{Ada-KV} by $+10.68\pp$ ($p=0.0002$) and \textsc{Duo-Text} by $+14.55\pp$ on ScreenSpot follow-ups, matches Full KV on ScreenSpot XQ ($62.20\%$ vs.\ $62.47\%$), and exhibits $92.08\%$ disjoint-half overlap ($r=0.9629$), while showing a mixed contrast against \textsc{SparseMM} ($+3.41\pp$ on ScreenSpot XQ, $-2.77\pp$ on DocVQA). Across additional smaller backbones, \baton{} achieves $88.8\%$ on \textsc{Qwen2.5-VL-3B} (vs.\ $49.6\%$ \textsc{PyramidKV}) and $81.8\%$ on \textsc{InternVL3.5-4B} DocVQA-150 (vs.\ $83.4\%$ Full KV). On hybrid \textsc{Qwen3.5-9B} (where only $1/4$ of layers use full softmax attention), retaining $50\%$ of full-attention heads preserves $93.78$ DocVQA and $89.73\%$ XQ, whereas tightening to $25\%$ drops DocVQA to $52.79$---documenting a clear architectural boundary where linear-attention compression leaves fewer redundant full-attention groups.

\begin{table}[t]
\centering
\caption{\textbf{Cross-Architecture Strong Baselines (\textsc{InternVL3.5-8B}, $35\%$ KV) and Hybrid Attention Exploration (\textsc{Qwen3.5-9B}).} On \textsc{InternVL3.5-8B}, \baton{} outperforms \textsc{Ada-KV}, \textsc{Duo-Text}, and outlier \textsc{Task-KV} on ScreenSpot while revealing mixed DocVQA trade-offs vs.\ \textsc{SparseMM} and tight-budget sensitivity on hybrid \textsc{Qwen3.5-9B}.}
\label{tab:crossarch}
\small
\setlength{\tabcolsep}{7pt}
\renewcommand{\arraystretch}{1.13}
\begin{tabular}{@{}l c c c c@{}}
\toprule
\hdrrow
\textbf{Model / Method} & \textbf{DocVQA} & \textbf{ChartQA} & \textbf{SS-FU} & \textbf{SS-XQ} \\
\midrule
\subhdr{5}{\textsc{InternVL3.5-8B} (35\% Visual KV; Disjoint A/B $r=0.9629$, $92.08\%$ overlap)} \\
Full KV ($100\%$) & 91.59 & 82.17 & 64.09 & 62.47 \\
Task-KV Per-Layer Outlier (TPAMI'26) & 56.13 & 60.00 & 16.02 & 16.01 \\
DuoAttention-Text (ICLR'25) & 72.71 & 70.00 & 47.51 & 46.98 \\
Ada-KV (NeurIPS'25) & 88.32 & 78.70 & 51.38 & 48.82 \\
SparseMM-Cont (ICCV'25) & \textbf{92.09} & 82.17 & 60.59 & 58.79 \\
\ourrow \textbf{\baton{}-Interp (Dev24)} & 89.32 & 83.04 & \textbf{62.25} & \textbf{62.20} \\
\ourrow \textbf{\baton{} Disjoint Split A / Split B} & 89.55 / 90.10 & \textbf{83.48} / 81.74 & 62.06 / 62.06 & 61.68 / 61.15 \\
\midrule
\subhdr{5}{\textsc{Qwen3.5-9B} Hybrid Linear+Full Attention (Exploratory)} \\
Full KV ($100\%$) & 94.50 & 84.40 & 90.20 & 91.52 \\
\baton{}-AttnMass ($50\%$ full layers) & \textbf{93.78} & \textbf{82.98} & \textbf{86.93} & \textbf{89.73} \\
\baton{}-AttnMass ($25\%$ full layers) & 52.79 & 63.83 & 82.35 & 86.61 \\
\bottomrule
\end{tabular}
\end{table}

\begin{figure}[t]
\centering
\includegraphics[width=\textwidth]{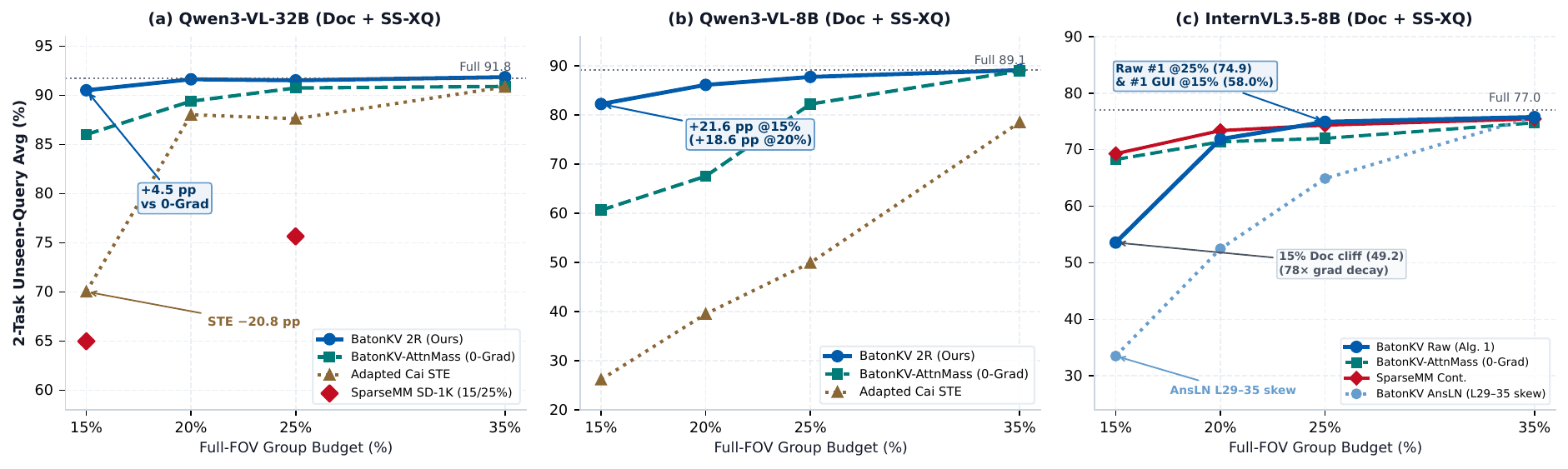}
\caption{\textbf{Cross-model and cross-family budget-dependence curves ($35\% \to 15\%$, unified DocVQA + SS-XQ average).} (a--b)~On \textsc{Qwen3-VL-32B} and \textsc{8B}, \baton{} remains flat down to $15\%$ while zero-grad \baton{}-AttnMass and adapted \textsc{Cai STE} degrade steeply (earlier $25\% \to 20\%$ onset on $8$B); \textsc{SparseMM SD-1K} is plotted only at measured $15\%$ and $25\%$ points. (c)~On \textsc{InternVL3.5-8B}, standard unnormalized \baton{}-Raw (Alg.~\ref{alg:baton}) fixes \textsc{AnsLN}'s deep-layer collapse, ranking first overall at $25\%$ ($74.91$) and first on GUI down to $15\%$ ($58.01\%$), while exposing an honest $15\%$ DocVQA cliff ($49.15$) driven by $78\times$ cross-depth residual gradient decay.}
\label{fig:budgetlaw}
\end{figure}

\textbf{Cross-Model Budget-Dependence Curves.} Fig.~\ref{fig:budgetlaw} traces $35\% \to 25\% \to 20\% \to 15\%$ across three models spanning two families (\textsc{Qwen3-VL-32B}, \textsc{Qwen3-VL-8B}, and \textsc{InternVL3.5-8B}; unified DocVQA + SS-XQ average). On both \textsc{Qwen3-VL} scales, relaxed $35\%$ budgets leave \baton{}-AttnMass within $0.17$--$0.95\pp$ of \baton{} 2R, whereas tightening to $15\%$ produces a clear budget-dependent separation: \baton{} declines modestly ($91.87 \to 90.53$ on $32$B; $89.16 \to 82.27$ on $8$B) while \baton{}-AttnMass falls to $86.03$ ($32$B, $-4.50\pp$; SS-XQ $p=0.003$, DocVQA $p=0.0004$) and $60.65$ ($8$B, $-21.62\pp$, $p=0.0001$), and adapted \textsc{Cai STE} drops to $70.03$ ($32$B) and $26.17$ ($8$B), with the smaller $8$B model exhibiting an earlier degradation onset ($25\% \to 20\%$). On non-Qwen \textsc{InternVL3.5-8B} (Fig.~\ref{fig:budgetlaw}(c)), per-layer residual gradient norms decay $78\times$ from L0 to L35 ($0.569 \to 0.0073$ on DocVQA), creating an instructive depth-scaling contrast: full $1/\|g_l\|$ layer normalization (\textsc{AnsLN}) over-corrects by packing $30/43$ Top-$15\%$ groups into late layers (L28--L35, mean depth $29.2$) and collapses sharply ($75.84 \to 33.52$). Removing \textsc{AnsLN} to use our standard unnormalized Algorithm~\ref{alg:baton} (\baton{}-Raw) restores strong cross-family transfer: it ranks first overall at $25\%$ ($74.91$ Avg2: $60.63\%$ SS-XQ, $89.20$ DocVQA, $+12.34\pp$ GUI / $+7.70\pp$ DocVQA over \textsc{AnsLN}, $p=0.0001$, and $+5.51\pp$ SS-XQ over \baton{}-AttnMass), remains ahead of \baton{}-AttnMass at $20\%$ ($71.86$ vs.\ $71.39$; $59.58\%$ SS-XQ, $84.14$ DocVQA), and ranks first on unseen GUI grounding across all four budgets down to $15\%$ ($62.20\% \to 60.63\% \to 59.58\% \to 58.01\%$, beating \baton{}-AttnMass by $+3.94\pp$ and \textsc{SparseMM} by $+9.72\pp$ at $15\%$). Only on DocVQA at extreme $15\%$ ($43/288$ groups) does \baton{}-Raw exhibit a sharp cliff ($84.14 \to 49.15$), as $7/43$ slots allocated to high-gradient shallow layers (L0--L8) displace $7$ mid-layer OCR readout groups (ranks $44$--$58$, mean depth $21.3$), where zero-gradient \baton{}-AttnMass ($82.46$) and continuous \textsc{SparseMM} ($90.28$) remain safer.

\begin{figure}[!htbp]
\centering
\includegraphics[width=\textwidth]{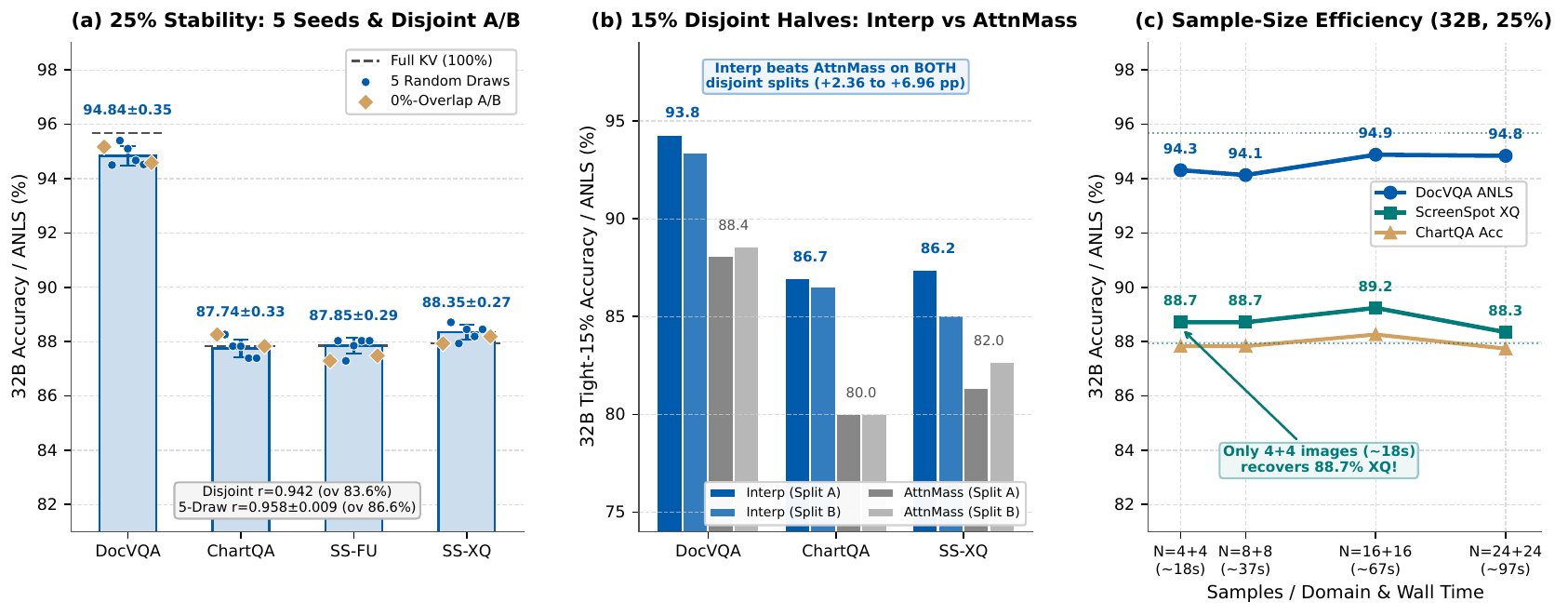}
\caption{\textbf{32B calibration stability and sample efficiency.} (a)~Five random draws and $0\%$-overlap halves cluster tightly ($\pm 0.27\pp$--$0.35\pp$) around Full KV at $25\%$. (b)~At $15\%$, \baton{}-Interp outperforms \textsc{AttnMass} on \emph{both} zero-overlap halves independently. (c)~Convergence with $N_c=4+4$ to $24+24$ probes.}
\label{fig:stab}
\end{figure}

\textbf{Multi-Draw Calibration Stability and Strictly Disjoint $4+4$ Seeds.} Table~\ref{tab:b18} and Fig.~\ref{fig:stab} audit calibration variance on \textsc{Qwen3-VL-32B}: zero-overlap $23+24$ halves ($r=0.9424$, $83.59\%$ top-$128$ overlap), five independent $24+24$ draws ($88.35 \pm 0.27\%$ SS-XQ at $25\%$), and \textbf{five strictly disjoint $4+4$ seeds ($0\%$ shared calibration images, $\sim 16\,$s each)} evaluated at the tight $15\%$ budget. Across all five disjoint $4+4$ seeds at $15\%$, \baton{} achieves \textbf{$86.93 \pm 0.90\%$} ScreenSpot XQ (range $85.83\%$--$88.19\%$) and \textbf{$92.37 \pm 1.06$} DocVQA ANLS (range $90.45$--$93.43$), with every individual $4+4$ seed outperforming $24+24$ \baton{}-AttnMass ($82.41\%$ XQ / $89.64$ DocVQA). Pairwise mask stability across the $10$ non-independent seed pairs averages Spearman $0.8056 \pm 0.0131$ ($67.14 \pm 2.73\%$ top-$77$ overlap; $71.72 \pm 2.54\%$ top-$128$ overlap; downstream evaluation is restricted to $15\%$).

\begin{table}[t]
\centering
\caption{\textbf{32B Multi-Draw Calibration Stability, Sample Efficiency, and 5 Disjoint $4+4$ Seeds.} Zero-overlap halves and five strictly disjoint $4+4$ seeds ($\sim 16\,$s calibration each) confirm tight downstream variance even at $15\%$ groups.}
\label{tab:b18}
\small
\setlength{\tabcolsep}{7pt}
\renewcommand{\arraystretch}{1.13}
\begin{tabular}{@{}l c c c c@{}}
\toprule
\hdrrow
\textbf{Calibration Draw / Size} & \textbf{DocVQA} & \textbf{ChartQA} & \textbf{SS-FU} & \textbf{SS-XQ} \\
\midrule
\subhdr{5}{25\% Budget ($K=128/512$; Disjoint $r=0.9424$, Top-$128$ overlap $83.6\%$)} \\
Disjoint Split A / Split B (Interp) & 95.17 / 94.58 & 88.26 / 87.83 & 87.29 / 87.48 & 87.93 / 88.19 \\
\ourrow \textbf{5-Draw Mean $\pm$ Std ($24+24$)} & 94.84$\pm$0.35 & 87.74$\pm$0.33 & 87.85$\pm$0.29 & \textbf{88.35$\pm$0.27} \\
Sample Size $N_c = 4+4$ ($\sim 18\,$s) / $16+16$ ($\sim 67\,$s) & 94.31 / 94.88 & 87.83 / 88.26 & 88.03 / 88.21 & 88.71 / \textbf{89.24} \\
\midrule
\subhdr{5}{15\% Tight Budget ($K=77/512$; 5-Draw $24+24$ $r=0.9582$; 5 Disjoint $4+4$ $r=0.8056$)} \\
\ourrow \textbf{Disjoint Split A / Split B (Interp, $23+24$)} & \textbf{94.31} / 93.38 & \textbf{86.96} / 86.52 & \textbf{86.74} / 85.45 & \textbf{87.40} / 85.04 \\
Disjoint Split A / Split B (AttnMass, $23+24$) & 88.12 / 88.59 & 80.00 / 80.00 & 81.95 / 83.06 & 81.36 / 82.68 \\
\ourrow \textbf{3-Draw Mean $\pm$ Std ($24+24$)} & 92.94$\pm$0.27 & 86.67$\pm$0.21 & 87.29$\pm$0.45 & \textbf{87.93$\pm$0.57} \\
\ourrow \textbf{5 Strictly Disjoint $4+4$ Seeds ($\sim 16\,$s each)} & 92.37$\pm$1.06 & --- & --- & \textbf{86.93$\pm$0.90} \\
\bottomrule
\end{tabular}
\end{table}

\needspace{6\baselineskip}
\section{From Compression to Visual Capability and Serving Efficiency}\label{sec:cap}

\subsection{Strict Per-Image Physical-INT8 Spatial Resolution Reallocation (32B)}
\begin{figure}[t]
\centering
\includegraphics[width=\textwidth]{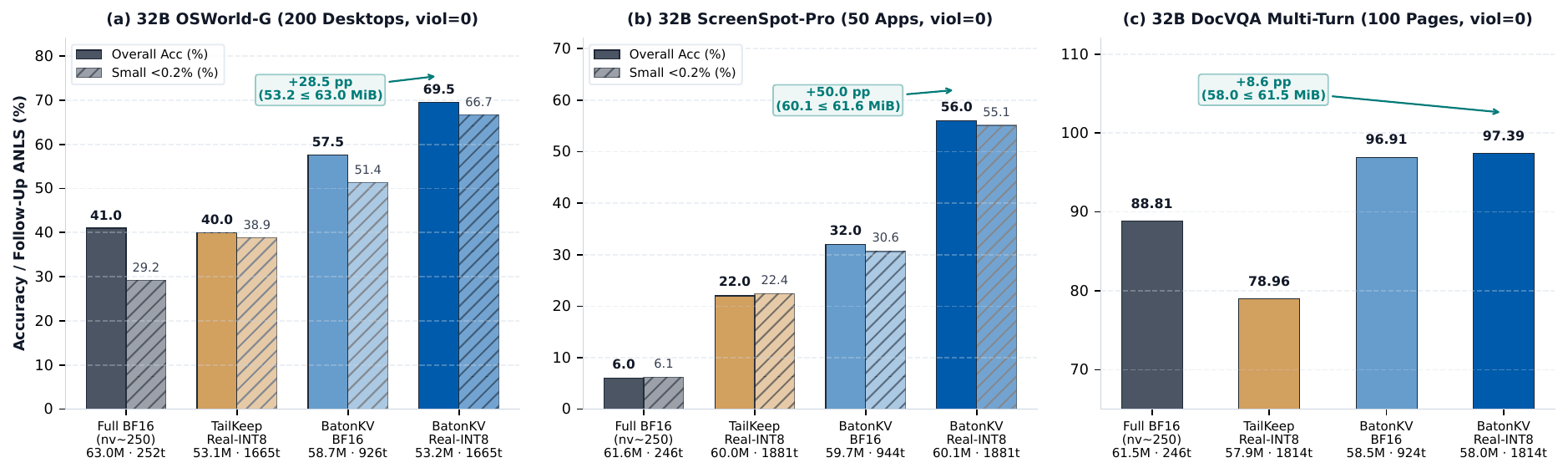}
\caption{\textbf{32B spatial resolution reallocation under strict per-image physical $\le$-byte budgets ($0/350$ violations).} Using real physical \texttt{torch.int8} + \texttt{FP16} scale storage, \baton{} achieves $+28.5\pp$ on OSWorld-G, $+50.0\pp$ ($9.3\times$) on high-resolution ScreenSpot-Pro, and $+8.6\pp$ on DocVQA while staying strictly at or below Full BF16 \texttt{nv256} physical bytes on every image.}
\label{fig:isokv}
\end{figure}

Compressing visual KV along the head dimension also lets a fixed \emph{physical} cache budget accommodate substantially higher spatial resolution. Unlike modeled-storage estimates, Table~\ref{tab:isokv} and Fig.~\ref{fig:isokv} evaluate \textbf{real physical \texttt{torch.int8} + \texttt{FP16} scale storage} on \textsc{Qwen3-VL-32B-Instruct} under a \textbf{strict per-image byte cap}: on every single test image across all three benchmarks ($350$ images total), actual GPU tensor bytes (including anchors and scales) are verified to satisfy $\text{PhysBytes}(\text{compressed}) \le \text{PhysBytes}(\text{Full BF16 }\texttt{nv256})$ with \textbf{$0/350$ violations} ($\text{max excess} = 0$ bytes; earlier modeled-INT8 4B/32B sweeps are archived in Appendix~\ref{app:abl}).

\begin{table}[!t]
\centering
\caption{\textbf{32B Spatial Resolution Reallocation Under Strict Per-Image Physical $\le$-Byte Budgets ($0/350$ Violations).} Every quantized run stores real physical \texttt{torch.int8} + \texttt{FP16} scales in GPU VRAM and enforces $\text{PhysBytes} \le \text{Full BF16}$ on $100\%$ of images (\texttt{viol=0}). Subset reports small targets ($<0.2\%$ screen area). $^\ddagger$ indicates $p=0.0001$ vs.\ Full BF16 ($10{,}000$-draw paired bootstrap).}
\label{tab:isokv}
\small
\setlength{\tabcolsep}{6.0pt}
\renewcommand{\arraystretch}{1.13}
\resizebox{\textwidth}{!}{%
\begin{tabular}{@{}l r r c c c@{}}
\toprule
\hdrrow
\textbf{Benchmark / Policy (Physical VRAM)} & \textbf{Mean $N_v$} & \textbf{Phys.\ KV (MiB)} & \textbf{Overall (\%)} & \textbf{Small $<0.2\%$} & \textbf{$\Delta$ vs.\ Full BF16} \\
\midrule
\subhdr{6}{Qwen3-VL-32B $\cdot$ \textsc{OSWorld-G} ($200$ desktops, $144$ small targets; $0/200$ byte violations)} \\
Full BF16 (\texttt{nv256} budget) & 251.9 & 62.98 & 41.00 & 29.17 & --- \\
TailKeep Real-INT8 & 1664.8 & 53.15 & 40.00 & 38.89 & $-1.00\pp$ \\
\baton{} BF16 & 926.5 & 58.65 & 57.50 & 51.39 & $+16.50\pp^\ddagger$ \\
\ourrow \textbf{\baton{} Real-INT8} & \textbf{1664.8} & \textbf{53.22} & \textbf{69.50} & \textbf{66.67 (2.29$\times$)} & $\mathbf{+28.50\pp^\ddagger}$ \\
\midrule
\subhdr{6}{Qwen3-VL-32B $\cdot$ \textsc{ScreenSpot-Pro} ($50$ stratified apps; $100\% \ge 2560$w, $52\% \ge 4$K; $0/50$ violations)} \\
Full BF16 (\texttt{nv256} budget) & 246.2 & 61.56 & 6.00 & 6.12 & --- \\
TailKeep Real-INT8 & 1880.8 & 60.01 & 22.00 & 22.45 & $+16.00\pp$ \\
\baton{} BF16 & 943.9 & 59.74 & 32.00 & 30.61 & $+26.00\pp$ \\
\ourrow \textbf{\baton{} Real-INT8} & \textbf{1880.8} & \textbf{60.07} & \textbf{56.00} & \textbf{55.10 (9.0$\times$)} & $\mathbf{+50.00\pp^\ddagger}$ \\
\midrule
\subhdr{6}{Qwen3-VL-32B $\cdot$ \textsc{DocVQA} Multi-Turn ($100$ pages; $0/100$ byte violations)} \\
Full BF16 (\texttt{nv256} budget) & 246.0 & 61.49 & 88.81 & --- & --- \\
TailKeep Real-INT8 & 1813.9 & 57.91 & 78.96 & --- & $-9.85\pp$ \\
\baton{} BF16 & 924.1 & 58.51 & 96.91 & --- & $+8.10\pp$ \\
\ourrow \textbf{\baton{} Real-INT8} & \textbf{1813.9} & \textbf{57.95} & \textbf{97.39} & --- & $\mathbf{+8.59\pp^\ddagger}$ \\
\bottomrule
\end{tabular}%
}
\end{table}

Table~\ref{tab:isokv} and Fig.~\ref{fig:isokv} show that reallocating physical visual cache from redundant heads to higher input resolution yields decisive gains without exceeding the baseline's physical byte footprint on any sample: $+28.50\pp\;[+21.00,+36.00]$ on \textsc{OSWorld-G} ($67$W/$10$L, $p=0.0001$; $+29.50\pp$ over \textsc{TailKeep} Real-INT8, elevating small targets $2.29\times$), $+50.00\pp\;[+36.00,+64.00]$ on high-resolution \textsc{ScreenSpot-Pro} ($26$W/$1$L, $p=0.0001$; $9.3\times$ overall and $9.0\times$ small targets, icon accuracy $6.67\% \to 26.67\%$, $+34.00\pp$ over \textsc{TailKeep} Real-INT8), and $+8.59\pp\;[+4.96,+12.52]$ on \textsc{DocVQA} ($41$W/$4$L, $p=0.0001$; $+18.43\pp$ over \textsc{TailKeep} Real-INT8).

\subsection{32B Physical Serving Efficiency and CUDA Operator Breakdown}\label{sec:serving}
\begin{figure}[!t]
\centering
\includegraphics[width=0.90\textwidth]{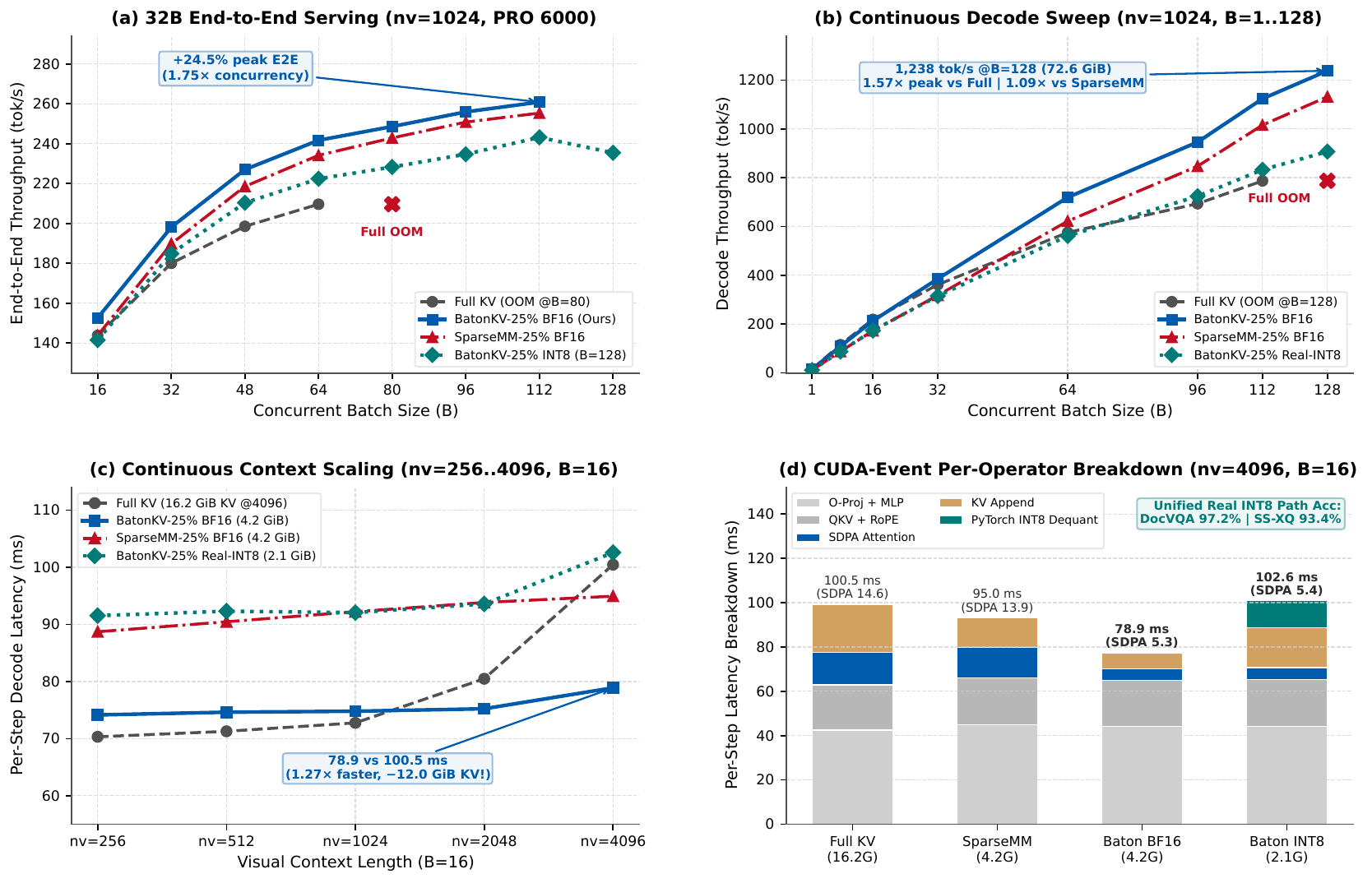}
\caption{\textbf{32B physical serving efficiency.} (a)~End-to-end multi-turn throughput ($+24.5\%$ peak vs.\ Full KV). (b)~Peak decode throughput reaches $1{,}238$ tok/s ($B=128$) vs.\ $787$ Full KV ($B=112$). (c)~Step latency scaling across $N_v \in \{256,\dots,4096\}$ at $B=16$. (d)~CUDA-event breakdown separating attention speedups ($2.75\times$) from unfused PyTorch INT8 dequantization overhead.}
\label{fig:sys}
\end{figure}

Table~\ref{tab:sys} and Fig.~\ref{fig:sys} benchmark physical serving on an NVIDIA RTX PRO~6000 ($96\,$GiB) across end-to-end multi-turn throughput ($N_v=1024$), continuous decode sweeps ($B \in \{1,\dots,128\}$), context-length scaling ($N_v \in \{256,\dots,4096\}$), and $5$-operator CUDA-event profiling. Extended application studies---a constructed $1{,}024$-frame physical INT8 retrieval stream on a $16\,$GB GPU ($3.04\,$GiB KV, Full BF16 OOM at $256$ frames) and closed-loop GUI agents (\textsc{MiniWoB}, \textsc{AndroidControl}, \textsc{Mind2Web})---are reported in Appendix~\ref{app:ext} (Fig.~\ref{fig:vidagent}).

\begin{table}[tbp]
\centering
\caption{\textbf{Physical 32B Serving Measurements on RTX PRO~6000.} The first block reports end-to-end multi-turn serving in decimal GB; the remaining blocks report GiB and decode step times on fixed-length buffers. Physical INT8 stores INT8 tensors with FP16 scales in GPU VRAM. $^*$Separate $64$-layer SDPA microbenchmark at $B=64, N_v=1024$.}
\label{tab:sys}
\small
\setlength{\tabcolsep}{6pt}
\renewcommand{\arraystretch}{1.13}
\resizebox{\textwidth}{!}{%
\begin{tabular}{@{}l c c c c c@{}}
\toprule
\hdrrow
\textbf{Regime / Policy} & \textbf{KV Size} & \textbf{Peak VRAM} & \textbf{Step / E2E} & \textbf{SDPA (ms)} & \textbf{Decode (tok/s)} \\
\midrule
\subhdr{6}{End-to-End Multi-Turn Serving ($N_v=1024$, peak feasible batch)} \\
Full KV (max $B=64$) & 17.53 & 97.95 & 209.6 tok/s & 13.75$^*$ & 618.9 \\
SparseMM-25\% ($B=112$) & 8.22 & 98.90 & 255.4 tok/s & 10.00$^*$ & 1202.1 \\
\ourrow \textbf{\baton{}-25\% BF16 ($B=112$)} & 8.22 & 98.90 & \textbf{260.9 tok/s} & \textbf{5.57$^*$} & \textbf{1239.2} \\
\baton{}-25\% INT8 ($B=128$) & \textbf{4.77} & 99.8 & 235.5 tok/s & --- & --- \\
\midrule
\subhdr{6}{Long Visual Context ($N_v=4096$, $B=16$, 5-Operator CUDA-Event Breakdown)} \\
Full KV & 16.19 & 78.8 & 100.5 ms & 14.6 & 159.2 \\
SparseMM-25\% ($5.75$ bkts/L) & 4.20 & 66.7 & 95.0 ms & 13.9 & 168.4 \\
\ourrow \textbf{\baton{}-25\% BF16 ($1.61$ bkts/L)} & 4.20 & 66.8 & \textbf{78.9 ms} & \textbf{5.3} & \textbf{202.8} \\
\baton{}-25\% Real-INT8 & \textbf{2.13} & \textbf{64.9} & 102.6 ms & 5.4 & 155.9 \\
\midrule
\subhdr{6}{Continuous Batch Sweep Peak Decode ($N_v=1024$, $B=1..128$)} \\
Full KV ($B=112$; OOM @$128$) & --- & 92.4 & 142.3 ms & 24.2 & 787 \\
SparseMM-25\% ($B=128$) & --- & 72.4 & 113.1 ms & 15.2 & 1132 \\
\ourrow \textbf{\baton{}-25\% BF16 ($B=128$)} & --- & 72.6 & \textbf{103.4 ms} & \textbf{10.3} & \textbf{1238} \\
\baton{}-25\% Real-INT8 ($B=128$) & --- & \textbf{68.3} & 141.1 ms & 10.3 & 907 \\
\bottomrule
\end{tabular}%
}
\end{table}

At $N_v=1024$, \baton{} BF16 raises peak end-to-end throughput from $209.6$ ($B=64$) to $260.9$ tok/s ($B=112$) and fixed-buffer decode throughput from $787$ ($B=112$) to $1{,}238$ tok/s ($B=128$, $1.57\times$), while cutting $64$-layer SDPA microbenchmark time from $13.75$ (Full) and $10.00$ (\textsc{SparseMM}) to $5.57\,$ms. At $N_v=4096, B=16$, total step time drops from $100.5$ to $78.9\,$ms and SDPA time drops $2.75\times$ ($14.6 \to 5.3\,$ms). Physical INT8 halves KV footprint again ($4.20 \to 2.13\,$GiB; scoring $97.21$ DocVQA ANLS on $100$ pages and $93.43\%$ XQ on $150$ ScreenSpot images) but increases unfused PyTorch step time to $102.6\,$ms due to separate dequantization kernels---a concrete motivation for fused INT8 FlashAttention kernels. Our SDK also imports committed KV tensors in \textsc{vLLM}~\cite{kwon2023vllm} and \textsc{SGLang}~\cite{zheng2024sglang} paged layouts (layout compatibility only; live schedulers were not benchmarked).

\Needspace{8\baselineskip}
\section{Discussion, Limitations, and Conclusion}\label{sec:conc}

\textbf{Limitations.} First, gains over spatial eviction narrow on coarse semantic and video tasks (\textsc{RefCOCO+}, \textsc{GQA}, \textsc{Video-MME}) where low-resolution gist suffices. Second, hybrid linear+full attention models (\textsc{Qwen3.5-9B}) retain fewer redundant full-attention layers and degrade sharply on dense OCR at $25\%$ full-layer retention; on non-Qwen \textsc{InternVL3.5-8B}, while standard unnormalized \baton{}-Raw leads overall at $25\%$ ($74.91$) and across all four budgets on GUI down to $15\%$ ($58.01\%$), steep $78\times$ cross-depth residual gradient decay still causes a $15\%$ DocVQA cliff ($84.14 \to 49.15$), whereas full layer normalization (\textsc{AnsLN}) over-corrects into L28--L35. Third, counterfactual transplantation tests conditional transfer on screened pairs under fixed Turn-1 history and does not establish per-head necessity or mask uniqueness. Fourth, our calibration draws come from a finite $48$-sample pool, and our matched-control $4$B/$8$B binarization diagnostics use a fixed-Turn-1 three-task panel distinct from the free-generation $32$B benchmark. Finally, while our $32$B Iso-KV evaluation enforces real physical \textsc{INT8} $\le$-byte budgets with $0/350$ violations, unfused PyTorch INT8 dequantization still incurs decode step overhead relative to BF16.

\textbf{Conclusion.} Under unseen multi-turn queries where future visual targets are unknown at compression time, allocating visual KV along the GQA head dimension avoids spatial holes without online scoring overhead. Across $8$ VLMs and $17$ benchmarks, we showed that head-selection accuracy becomes decisive under tight budgets, explained the local GQA softmax saturation boundary and deployment binarization cost that favor parameter-free one-round answer cross-entropy gradients over iterative hidden-state MSE distillation, proved that counterfactual causal transfer predicts held-out $15\%$ compression across $12$ masks ($r=0.901$), and verified both physical $32$B BF16 serving speedups ($2.75\times$ faster SDPA, $1.57\times$ peak decode throughput) and strict zero-violation physical \textsc{INT8} spatial-resolution gains ($+28.5\pp$ OSWorld-G, $+50.0\pp$ ScreenSpot-Pro).

\textbf{Tool use.} Generative AI tools, including Google Antigravity and OpenAI Codex, assisted with software development, experiment orchestration, manuscript preparation, statistical audit scripting, and verification of reported figures against archived experiment files. The authors reviewed all AI-generated content, take full responsibility for this paper, and verify that all reported experimental numbers derive from actual runs.


{\footnotesize
\setlength{\bibsep}{2.2pt plus 0.4pt}
\interlinepenalty=10000
\bibliographystyle{unsrtnat}
\bibliography{references}
}

\clearpage
\appendix

\section{Synchronized Paired Clustered Bootstrap \& DiD Statistical Audit}\label{app:stats}
Table~\ref{tab:app_stats} consolidates synchronized four-task paired clustered bootstrap $95\%$ confidence intervals ($10{,}000$ resamples clustered by image/page/desktop), two-sided cluster sign-flip permutation $p$-values, and four-policy difference-in-differences (DiD) interaction tests across our primary comparisons and earlier single-task audits ($5{,}000$--$10{,}000$ resamples; nominal $p$-values without family-wise adjustment).

\begin{table}[ht!]
\centering
\captionsetup{skip=3pt}
\caption{\textbf{Consolidated Paired Clustered Bootstrap \& DiD Audit.} Differences $\Delta$ are in percentage points ($\pp$, A minus B). Synchronized Macro-4 intervals resample all four task clusters jointly ($10{,}000$ draws).}
\label{tab:app_stats}
\small
\setlength{\tabcolsep}{7.5pt}
\renewcommand{\arraystretch}{0.96}
\resizebox{\textwidth}{!}{%
\begin{tabular}{@{}ll r c c c@{}}
\toprule
\hdrrow
\textbf{Suite / Metric} & \textbf{Paired Contrast (A vs.\ B)} & \textbf{$\Delta$ (pp)} & \textbf{95\% Clustered CI} & \textbf{Perm.\ $p$} & \textbf{Scope / W:L} \\
\midrule
\subhdr{6}{32B Unified Macro-4 vs.\ Peer-Reviewed Baselines (10,000-Draw Synchronized Bootstrap)} \\
32B Macro-4 @25\% & \baton{} 2R vs.\ Task-KV Official (TPAMI'26) & $+49.30$ & $[+46.16,\,+52.45]$ & $0.0001$ & Primary \\
32B Macro-4 @25\% & \baton{} 2R vs.\ Task-KV More-Middle (TPAMI'26) & $+39.54$ & $[+36.64,\,+42.41]$ & $0.0001$ & Primary \\
32B Macro-4 @25\% & \baton{} 2R vs.\ SparseMM Official SynthDoG-1K & $+14.71$ & $[+12.57,\,+16.93]$ & $0.0001$ & Primary \\
32B Macro-4 @25\% & \baton{} 1R MaxPct vs.\ SparseMM SynthDoG-1K & $+15.23$ & $[+13.10,\,+17.44]$ & $0.0001$ & Primary \\
32B Macro-4 @15\% & \baton{} 2R vs.\ Task-KV Official (TPAMI'26) & $+65.13$ & $[+62.20,\,+68.11]$ & $0.0001$ & Primary \\
32B Macro-4 @15\% & \baton{} 2R vs.\ SparseMM Official SynthDoG-1K & $+24.56$ & $[+21.96,\,+27.16]$ & $0.0001$ & Primary \\
\midrule
\subhdr{6}{32B Attribution Ladder \& Softmax Gate Contrasts (B25, Unified Macro-4)} \\
32B Macro-4 @15\% & 1R Post MaxPct vs.\ 1R Pre MaxPct & $+1.31$ & $[-0.05,\,+2.72]$ & $0.0646$ & Primary \\
32B Macro-4 @25\% & 1R Post MaxPct vs.\ 1R Pre MaxPct & $+0.77$ & $[-0.10,\,+1.70]$ & $0.0996$ & Primary \\
32B Macro-4 @15\% & 2R MaxPct vs.\ 1R MaxPct & $+0.11$ & $[-0.82,\,+1.10]$ & $0.8250$ & Primary \\
32B Macro-4 @25\% & 2R MaxPct vs.\ 1R MaxPct & $-0.52$ & $[-1.10,\,-0.03]$ & $0.0572$ & Primary \\
32B Macro-4 @15\% & 1R Joint vs.\ Duo-Visual CE & $+1.54$ & $[+0.19,\,+2.97]$ & $0.0316$ & Primary \\
32B Macro-4 @25\% & 1R MaxPct vs.\ Duo-Visual CE & $+2.28$ & $[+1.06,\,+3.55]$ & $0.0004$ & Primary \\
32B Macro-4 @15\% & Duo-Visual CE vs.\ Duo-Visual MSE & $+40.88$ & $[+37.98,\,+43.83]$ & $0.0001$ & Primary \\
32B Macro-4 @25\% & Duo-Visual CE vs.\ Duo-Visual MSE & $+3.50$ & $[+1.79,\,+5.28]$ & $0.0002$ & Primary \\
32B Macro-4 DiD & (Duo-CE $-$ Duo-MSE @15\%) $-$ (@25\%) & $+37.38$ & $[+34.30,\,+40.52]$ & $0.0001$ & Interaction \\
32B Macro-4 @15\% & \baton{} 2R vs.\ AttnMass & $+4.75$ & $[+3.15,\,+6.41]$ & $0.0001$ & Primary \\
32B Macro-4 @15\% & \baton{} 1R Joint vs.\ AttnMass & $+5.40$ & $[+3.78,\,+7.11]$ & $0.0001$ & Primary \\
32B Macro-4 DiD & (2R $-$ AttnMass @15\%) $-$ (@25\%) & $+4.04$ & $[+2.28,\,+5.87]$ & $0.0001$ & Interaction \\
\midrule
\subhdr{6}{8B \& 32B Controlled $3\times 2$ Factor Decoupling vs.\ Adapted Cai et al.\ (B24, Unified Macro-4)} \\
8B $3\times 2$ Anchors & \baton{} vs.\ Adapted STE ($m=35/288$) & $+21.71$ & $[+19.33,\,+24.17]$ & $0.0001$ & Primary \\
8B $3\times 2$ Dyn $\mathcal{F}$ & \baton{} vs.\ Adapted STE ($m=35/288$) & $+25.03$ & $[+22.30,\,+27.83]$ & $0.0001$ & Primary \\
8B $3\times 2$ DiD & (Baton$-$STE $|$ Dyn$\mathcal{F}$) $-$ ($|$ Anchors) & $+3.32$ & $[+0.02,\,+6.64]$ & $0.0500$ & Interaction \\
8B Binary @15\% & \baton{} vs.\ AttnMass (Budget DiD $+15.58\pp$) & $+18.01$ & $[+15.66,\,+20.46]$ & $0.0001$ & Primary \\
8B Binary 25\%/15\% & \baton{} vs.\ Adapted STE Binary & $+32.76 / +43.64$ & $[+30.0,+35.5] / [+40.8,+46.5]$ & $0.0001$ & Primary \\
32B $3\times 2$ Anchors & \baton{} vs.\ Adapted STE ($m=62/512$) & $+13.59$ & $[+11.35,\,+15.85]$ & $0.0001$ & Primary \\
32B $3\times 2$ Dyn $\mathcal{F}$ & \baton{} vs.\ Adapted STE ($m=62/512$) & $+21.87$ & $[+19.41,\,+24.41]$ & $0.0001$ & Primary \\
32B $3\times 2$ Baton & Fixed Anchors vs.\ Online Dyn $\mathcal{F}$ & $-0.44$ & $[-1.75,\,+0.87]$ & $0.5188$ & Primary \\
32B $3\times 2$ DiD & (Baton$-$STE $|$ Dyn$\mathcal{F}$) $-$ ($|$ Anchors) & $+8.29$ & $[+5.32,\,+11.27]$ & $0.0001$ & Interaction \\
32B Binary 25\%/15\% & \baton{} vs.\ Adapted STE Binary & $+5.44 / +23.88$ & $[+3.81,+7.08] / [+21.3,+26.5]$ & $0.0001$ & Primary \\
\midrule
\subhdr{6}{Single-Task Paired Audits: B16, B17 Fixed-Multiset, B19 Transplant, Iso-KV, InternVL3.5-8B} \\
SS-369 FU @25\% & \baton{} 2R vs.\ KVzip / Ada-KV / Duo-Text & $+51.20 / +37.02 / +7.55$ & $[+46.7,+55.6]$ etc. & $0.0002$ & $283/5$, $210/9$, $50/9$ \\
SS-369 FU @25\%/15\% & Locked \baton{} vs.\ Locked SparseMM (B17) & $+19.89 / +44.01$ & $[+16.3,+23.5] / [+39.6,+48.3]$ & $0.0002$ & $109/1$, $244/5$ \\
GUI / Doc Transp.\ 77h & \baton{} vs.\ Duo-Visual MSE ($N=80$) & $+72.50 / +61.49$ & $[+62.5,+82.5] / [+50.5,+72.1]$ & $0.0001$ & $58/0$, $56/1$ \\
GUI Transp.\ 77h & \baton{} vs.\ SparseMM ($N=80$) & $+78.75$ & $[+70.00,\,+87.50]$ & $0.0001$ & $63/0$ \\
Disjoint OCR 77h (B27) & \baton{} 2R vs.\ AttnMass ($100$ disj.\ pages) & $+11.86$ & $[+5.57,\,+18.76]$ & $0.0005$ & $21/4$ \\
Disjoint OCR 77h (B27) & \baton{} 2R vs.\ 1R Pre-Softmax ($100$ pages) & $+4.52$ & $[+0.19,\,+9.19]$ & $0.0531$ & $12/5$ \\
Disjoint OCR 77h (B27) & \baton{} 2R vs.\ Duo-MSE / Cai STE & $+71.47 / +74.42$ & $[+63.5,+79.3] / [+66.5,+81.8]$ & $0.0001$ & $83/0$, $85/0$ \\
32B Phys.\ INT8 OSW (B28) & \baton{} Real-INT8 vs.\ Full BF16 ($0/200$ viol.) & $+28.50$ & $[+21.00,\,+36.00]$ & $0.0001$ & $67/10$ \\
32B Phys.\ INT8 SS-Pro & \baton{} Real-INT8 vs.\ Full BF16 ($0/50$ viol.) & $+50.00$ & $[+36.00,\,+64.00]$ & $0.0001$ & $26/1$ \\
32B Phys.\ INT8 DocVQA & \baton{} Real-INT8 vs.\ Full BF16 ($0/100$ viol.) & $+8.59$ & $[+4.96,\,+12.52]$ & $0.0001$ & $41/4$ \\
InternVL SS-369 FU & \baton{} Split A vs.\ Ada-KV / Duo-Text & $+10.68 / +14.55$ & $[+7.20,+14.2] / [+11.1,+18.2]$ & $0.0002$ & $75/17$, $87/8$ \\
\bottomrule
\end{tabular}%
}
\end{table}

\section{Detailed Theoretical Derivations and Diagnostic Tables}\label{app:theory}

\subsection{Exact Per-Token KL Decomposition and 4B/8B Three-Order Diagnostics}
For any reference token $y$ with vocabulary logits $z_a, z_b$ and softmax probabilities $p_a, p_b$ under continuous gate $a$ and binary gate $b=\mathrm{TopK}(a)$, the deployment binarization cost obeys the exact (non-first-order) identity:
\begin{equation}
\ell(z_b, y) - \ell(z_a, y) \;=\; (p_a - e_y)^\top (z_b - z_a) + \mathrm{KL}(p_a \Vert p_b).
\label{eq:exact_kl}
\end{equation}
Separately, writing $r=\|b-a\|_1/2$ and $u=(L_b-L_a)/r$, the binarization cost difference between MSE and CE equals $\bar{u}(r_M - r_C) + \bar{r}(u_M - u_C)$. Table~\ref{tab:app_4090} summarizes the matched-control $4$B and $8$B fixed-Turn-1 three-order diagnostics ($369$ ScreenSpot + $200$ DocVQA + $192$ ChartQA $=761$ items; held-out $569$ items disjoint from the original $192$-item panel; three fixed calibration orders $3025, 4025, 5025$), including worst-case length-truncation sensitivity bounds (allowing capped outputs to take any score in $[0,1]$). On $4$B and $8$B at Epoch~1, the KL terms have opposite signs ($+0.109\;[+0.022,+0.196]$ on $4$B vs.\ $-0.097\;[-0.219,+0.023]$ on $8$B), confirming that no single KL-amplification mechanism explains all cases.

\begin{table}[ht!]
\centering
\caption{\textbf{Matched-Control 4B/8B Fixed-Turn-1 Three-Order Diagnostics (All $761$ vs.\ Held-Out $569$ Items \& Two New Orders).} Values in percentage points ($\pp$) with image-clustered $95\%$ CIs (fixed $48$ calibration images). Truncation bounds allow every capped generation (ScreenSpot $24$, DocVQA $32$, ChartQA $24$ max tokens) arbitrary $[0,1]$ scores.}
\label{tab:app_4090}
\small
\setlength{\tabcolsep}{6.0pt}
\renewcommand{\arraystretch}{1.08}
\resizebox{\textwidth}{!}{%
\begin{tabular}{@{}l r r r c@{}}
\toprule
\hdrrow
\textbf{Model \& Contrast (Fixed-Turn-1 3-Task Panel)} & \textbf{All 761 (3 Orders)} & \textbf{New 569 (3 Orders)} & \textbf{New 569 (2 New Ord.)} & \textbf{Trunc.\ Range (761)} \\
\midrule
4B $\cdot$ CE Ep3 $-$ Ep1 & $-2.12\;[-3.40,-0.81]$ & $-2.32\;[-3.95,-0.72]$ & $+0.87\;[-0.94,+2.64]$ & $[-2.31,-1.81]$ \\
4B $\cdot$ 1R $|$Grad$|$ $-$ CE Ep3 & $+6.05\;[+3.65,+8.57]$ & $+5.98\;[+3.00,+9.02]$ & $+3.64\;[+0.76,+6.63]$ & $[+5.71,+7.66]$ \\
4B $\cdot$ 2R Post $-$ CE Ep3 & $+7.86\;[+5.43,+10.35]$ & --- & --- & $[+7.61,+8.56]$ \\
4B $\cdot$ CE $-$ MSE (Ep1 $\to$ Ep3 DiD) & $-4.40\;[-6.52,-2.29]$ & $-4.82\;[-7.43,-2.18]$ & $-6.51\;[-9.71,-3.28]$ & --- \\
\midrule
8B $\cdot$ CE Ep3 $-$ Ep1 & $-3.44\;[-4.83,-2.10]$ & $-2.77\;[-4.34,-1.25]$ & $+0.06\;[-1.55,+1.66]$ & $[-3.61,-3.11]$ \\
8B $\cdot$ 1R $|$Grad$|$ $-$ CE Ep3 & $+7.46\;[+5.12,+9.86]$ & $+7.69\;[+4.82,+10.67]$ & $+5.72\;[+2.77,+8.82]$ & $[+7.12,+7.46]$ \\
8B $\cdot$ 2R Post $-$ CE Ep3 & $+7.31\;[+4.89,+9.79]$ & --- & --- & $[+6.97,+7.47]$ \\
8B $\cdot$ CE $-$ MSE (Ep1 $\to$ Ep3 DiD) & $-4.44\;[-6.45,-2.52]$ & $-3.85\;[-6.11,-1.66]$ & $-2.40\;[-4.61,-0.17]$ & --- \\
\bottomrule
\end{tabular}%
}
\end{table}

\subsection{32B \texorpdfstring{$\ell_1$}{L1} Gate-Projection Distance Bound, Recovered-Group Enrichment, and Turn-1 Controls}
For any continuous gate vector $a \in [0,1]^N$ with sum $s=\sum_i a_i$ and sorted values $a_{(1)}\ge\dots\ge a_{(N)}$, the $\ell_1$ projection distance to $b_K = \mathrm{TopK}(a)$ satisfies:
\begin{equation}
|s - K| \;\le\; D_K = \|b_K - a\|_1 = s + K - 2\sum_{i=1}^K a_{(i)} \;\le\; s + K - \frac{2Ks}{N}.
\label{eq:l1bound}
\end{equation}
On $32$B ($N=512$), \textsc{Duo-Visual MSE} and \textsc{Duo-Visual CE} yield mean gates $0.4600$ ($s_M \in [235.49, 235.55]$) and $0.0871$ ($s_C \in [44.57, 44.62]$). At $K=77$, MSE moves by at least $158.49$ while CE moves by at most $108.20$, forcing a projection-distance gap of at least $\mathbf{50.29}$. This gap remains analytically positive whenever $K < 104.548$, derived from $(s_M^- - s_C^+)/(2 - 2s_C^+/512)$. Relaxing $K$ from $77$ to $128$ reduces MSE's distance ($158.77 \to 113.00$) while \emph{increasing} CE's distance by at least $15.44$ even as CE's accuracy rises slightly, proving that $\ell_1$ distance diagnoses budget mismatch but does not alone predict accuracy.

When \textsc{Duo-Visual MSE} is relaxed from $77$ to $128$ groups, its $51$ newly recovered groups capture significantly more Top-$77$ heads of all three visual reference rankings than a layer-matched random hypergeometric null: \baton{}-Interp $17$ (null $9.91\;[6,14]$), \textsc{AttnMass} $20$ (null $11.65\;[8,16]$), and \textsc{SparseMM} $15$ (null $8.35\;[5,12]$), vs.\ \textsc{Duo-Text} $8$ (null $5.26\;[2,9]$). Furthermore, isolating Turn-2 accuracy conditioned on \emph{both policies answering Turn-1 identically with full score} confirms that the $32$B $15\%$ gap between \baton{}-Interp and \textsc{Duo-Visual MSE} is not driven by Turn-1 errors: $+45.15\pp$ on DocVQA ($167$ pairs; arbitrary-order conservative lower bound $+35.13\pp$), $+25.15\pp$ on ChartQA ($171$ pairs; lower bound $+11.03\pp$), and $+49.04\pp$ on ScreenSpot ($314$ pairs; lower bound $+38.58\pp$).

\subsection{Exact Two-Block Chunked Streaming Attention}
For long-stream evaluation (Appendix~\ref{app:ext}), materializing a dense mask over the current chunk and all retained history exhausts memory. Instead, current queries attend to the retained past and causally to the new chunk, merging outputs via exact log-sum-exp normalization:
\begin{proposition}[Exact Two-Block Chunked Streaming Attention]\label{prop:lse}
Let $O_1, \ell_1$ denote attention output and log-sum-exp normalizer over the retained past, and $O_2, \ell_2$ denote causal attention within the current chunk of length $S$. With $m = \max(\ell_1, \ell_2)$ and $w_i = \exp(\ell_i - m)$, the exact joint output is $O = (w_1 \odot O_1 + w_2 \odot O_2)/(w_1 + w_2)$, requiring only $O(S)$ normalization state per head (excluding KV, projections, and kernel temporaries).
\end{proposition}

\section{Full Controlled Ablation and Supplementary Baseline Tables}\label{app:abl}

\begin{table}[ht!]
\centering
\caption{\textbf{Full 32B Exact Fixed-Multiset Rank Swap (\textsc{B17}, \textsc{Qwen3-VL-32B}).} Every locked-multiset policy shares the identical sorted multiset of $512$ per-head lengths on each image; only head order varies.}
\label{tab:b17}
\small
\setlength{\tabcolsep}{7pt}
\renewcommand{\arraystretch}{1.08}
\begin{tabular}{@{}l c c c c c@{}}
\toprule
\hdrrow
\textbf{Allocation + Head Ranking} & $\rho_{\text{vis}}$ (SS) & \textbf{DocVQA} & \textbf{ChartQA} & \textbf{SS-FU} & \textbf{SS-XQ} \\
\midrule
Flat Continuous (\baton{} percentile rank, $0$ full) & 0.2593 & 87.75 & 79.13 & 55.99 & 52.23 \\
Locked Continuous (SparseMM rank) & 0.2593 & 94.61 & 87.39 & 67.96 & 67.72 \\
Locked Continuous (Duo-Text rank) & 0.2593 & 93.65 & 83.91 & 75.87 & 73.49 \\
Locked Continuous (AttnMass rank) & 0.2593 & 94.30 & \textbf{88.70} & 86.19 & 85.83 \\
\ourrow \textbf{Locked Continuous (\baton{} 2R rank)} & 0.2593 & 94.78 & 87.39 & \textbf{87.85} & \textbf{88.19} \\
Binary $\{N_v, 4\}$ (\baton{} 2R, $0\,$ms) & 0.2593 & \textbf{95.47} & 87.83 & 87.11 & 87.66 \\
\midrule
Locked Continuous (SparseMM rank) & 0.1609 & \textbf{94.30} & 85.22 & 40.70 & 40.68 \\
Locked Continuous (AttnMass rank) & 0.1609 & 91.93 & \textbf{86.09} & 82.32 & 81.10 \\
Locked Continuous (\baton{} 2R rank) & 0.1609 & 93.78 & 85.65 & 84.71 & 84.25 \\
\ourrow \textbf{Binary $\{N_v, 4\}$ (\baton{} 2R, $0\,$ms)} & 0.1609 & 93.97 & \textbf{86.09} & \textbf{87.11} & \textbf{87.14} \\
\bottomrule
\end{tabular}
\end{table}

\begin{table}[ht!]
\centering
\caption{\textbf{Full Controlled $3\times 2$ Factor Decoupling on \textsc{Qwen3-VL-8B} ($m=35/288$) and \textsc{Qwen3-VL-32B} ($m=62/512$) vs.\ Task-/Budget-Adapted Contemporaneous Cai et al.~\cite{cai2026spatialxai} (\textsc{B24}).} Includes matched $3\times 2$ cells (no MGLP), native MGLP / Bg-Only variants, and same-binary $\{N_v,4\}$ comparisons at $25\%$ and $15\%$. Selection latency measured on DocVQA.}
\label{tab:b24}
\small
\setlength{\tabcolsep}{4.8pt}
\renewcommand{\arraystretch}{1.04}
\resizebox{\textwidth}{!}{%
\begin{tabular}{@{}l cc cccc r r@{}}
\toprule
\hdrrow
\textbf{Policy} & \textbf{Doc $\rho_{\text{vis}}$} & \textbf{SS $\rho_{\text{vis}}$} & \textbf{Doc-FU} & \textbf{Chart-FU} & \textbf{SS-XQ} & \textbf{OSW-All} & \textbf{Macro-4} & \textbf{Sel.\ ms} \\
\midrule
\subhdr{9}{\textsc{Qwen3-VL-8B-Instruct} ($288$ KV groups; $3\times 2$ cross uses $m=35$ full groups)} \\
Full KV ($100\%$) & 100.00\% & 100.00\% & 94.01 & 82.17 & 84.25 & 49.78 & 77.55 & 0.00 \\
Cross A: Adapted STE heads + Fixed Anchors & 24.93\% & 24.89\% & 70.42 & 67.39 & 44.62 & 17.90 & 50.08 & 0.00 \\
Cross B: Adapted STE heads + Online Dyn $\mathcal{F}$ & 24.93\% & 24.89\% & 44.96 & 51.74 & 40.42 & 18.78 & 38.97 & 0.53 \\
\ourrow \textbf{Cross C: \baton{} heads + Fixed Anchors} & 24.93\% & 24.89\% & \textbf{85.53} & \textbf{77.39} & \textbf{80.58} & \textbf{43.67} & \textbf{71.79} & 0.00 \\
Cross D: \baton{} heads + Online Dyn $\mathcal{F}$ & 24.93\% & 24.89\% & 75.15 & 69.13 & 69.82 & 41.92 & 64.01 & 0.41 \\
Cross E: AttnMass heads + Fixed Anchors & 24.93\% & 24.89\% & 68.14 & 71.30 & 66.14 & 34.93 & 60.13 & 0.00 \\
Cross F: AttnMass heads + Online Dyn $\mathcal{F}$ & 24.93\% & 24.89\% & 50.90 & 60.87 & 62.47 & 31.44 & 51.42 & 0.53 \\
Native Cai MGLP ($25\%$) & 24.93\% & 24.89\% & 40.80 & 51.74 & 34.65 & 13.97 & 35.29 & 0.50 \\
Native Cai Bg-Only MGLP ($25\%$) & 24.93\% & 24.89\% & 32.24 & 55.65 & 46.72 & 21.40 & 39.00 & 0.50 \\
Same-Binary $25\%$: Adapted STE & 25.46\% & 25.93\% & 77.58 & 64.78 & 22.31 & 6.99 & 42.92 & 0.00 \\
Same-Binary $25\%$: AttnMass & 25.46\% & 25.93\% & 83.16 & 78.26 & 81.36 & \textbf{50.22} & 73.25 & 0.00 \\
\ourrow \textbf{Same-Binary $25\%$: \baton{}} & 25.46\% & 25.93\% & \textbf{91.30} & \textbf{80.43} & \textbf{84.25} & 46.72 & \textbf{75.68} & 0.00 \\
Native Cai MGLP ($15\%$) & 14.92\% & 14.82\% & 25.24 & 44.78 & 9.19 & 4.80 & 21.00 & 0.38 \\
Same-Binary $15\%$: Adapted STE & 15.45\% & 15.98\% & 38.69 & 52.61 & 13.65 & 4.37 & 27.33 & 0.00 \\
Same-Binary $15\%$: AttnMass & 15.45\% & 15.98\% & 55.95 & 67.83 & 65.35 & 22.71 & 52.96 & 0.00 \\
\ourrow \textbf{Same-Binary $15\%$: \baton{}} & 15.45\% & 15.98\% & \textbf{82.38} & \textbf{74.78} & \textbf{82.15} & \textbf{44.54} & \textbf{70.96} & 0.00 \\
\midrule
\subhdr{9}{\textsc{Qwen3-VL-32B-Instruct} ($512$ KV groups; $3\times 2$ cross uses $m=62$ full groups)} \\
Full KV ($100\%$) & 100.00\% & 100.00\% & 95.62 & 87.83 & 87.93 & 63.76 & 83.78 & 0.00 \\
Cross A: Adapted STE heads + Fixed Anchors & 24.90\% & 24.85\% & 80.11 & 82.61 & 72.97 & 36.24 & 67.98 & 0.00 \\
Cross B: Adapted STE heads + Online Dyn $\mathcal{F}$ & 24.90\% & 24.85\% & 71.40 & 66.96 & 67.72 & 34.50 & 60.15 & 0.47 \\
\ourrow \textbf{Cross C: \baton{} heads + Fixed Anchors} & 24.90\% & 24.85\% & 92.79 & \textbf{86.09} & \textbf{87.14} & 60.26 & 81.57 & 0.00 \\
\ourrow \textbf{Cross D: \baton{} heads + Online Dyn $\mathcal{F}$} & 24.90\% & 24.85\% & \textbf{92.82} & 85.65 & \textbf{87.14} & \textbf{62.45} & \textbf{82.01} & 0.43 \\
Cross E: AttnMass heads + Fixed Anchors & 24.90\% & 24.85\% & 88.47 & 84.78 & 82.94 & 59.83 & 79.01 & 0.00 \\
Cross F: AttnMass heads + Online Dyn $\mathcal{F}$ & 24.90\% & 24.85\% & 84.99 & 80.87 & 83.99 & 57.64 & 76.87 & 0.43 \\
Native Cai MGLP ($25\%$) & 24.90\% & 24.85\% & 71.66 & 65.22 & 67.19 & 34.06 & 59.53 & 0.44 \\
Native Cai Bg-Only MGLP ($25\%$) & 24.90\% & 24.85\% & 51.32 & 73.48 & 77.17 & 44.98 & 61.74 & 0.43 \\
Same-Binary $25\%$: Adapted STE & 25.46\% & 25.93\% & 90.48 & 81.30 & 84.78 & 54.59 & 77.79 & 0.00 \\
Same-Binary $25\%$: AttnMass & 25.46\% & 25.93\% & 94.13 & 86.52 & 87.40 & \textbf{62.01} & 82.51 & 0.00 \\
\ourrow \textbf{Same-Binary $25\%$: \baton{}} & 25.46\% & 25.93\% & \textbf{95.42} & \textbf{87.83} & \textbf{87.66} & \textbf{62.01} & \textbf{83.23} & 0.00 \\
Native Cai MGLP ($15\%$) & 14.89\% & 14.89\% & 67.65 & 68.70 & 59.06 & 19.21 & 53.66 & 0.44 \\
Same-Binary $15\%$: Adapted STE & 15.56\% & 16.09\% & 72.61 & 70.00 & 67.45 & 20.09 & 57.54 & 0.00 \\
Same-Binary $15\%$: AttnMass & 15.56\% & 16.09\% & 89.64 & 79.57 & 82.41 & 55.02 & 76.66 & 0.00 \\
\ourrow \textbf{Same-Binary $15\%$: \baton{}} & 15.56\% & 16.09\% & \textbf{93.92} & \textbf{86.09} & \textbf{87.14} & \textbf{58.52} & \textbf{81.42} & 0.00 \\
\bottomrule
\end{tabular}%
}
\end{table}

\begin{table}[ht!]
\centering
\caption{\textbf{Full 12-Mask Disjoint-Page Predictive Causal Transplantation Audit (\textsc{B27}, 32B, $77/512$ Groups).} Causal transfer on $80$ GUI pairs and $100$ strictly disjoint OCR pages predicts held-out $15\%$ compression across all $12$ masks ($r=0.901, \rho=0.916, p=0.0005$).}
\label{tab:b27}
\small
\setlength{\tabcolsep}{5.2pt}
\renewcommand{\arraystretch}{1.06}
\resizebox{\textwidth}{!}{%
\begin{tabular}{@{}l ccc cccc r@{}}
\toprule
\hdrrow
\textbf{15\% Mask ($77/512$ Groups)} & \textbf{GUI Flip} & \textbf{Disj.\ OCR} & \textbf{OCR $\ge 0.8$} & \textbf{SS-XQ} & \textbf{OSW-G} & \textbf{DocVQA} & \textbf{ChartQA} & \textbf{Macro-4} \\
\midrule
\ourrow \textbf{\baton{} 1R Joint} & \textbf{100.00} & 94.73 & 94.00 & 88.19 & \textbf{60.26} & 92.85 & \textbf{86.96} & \textbf{82.06} \\
\ourrow \textbf{\baton{} 2R (Ref.)} & 98.75 & 96.46 & 97.00 & 87.14 & 58.52 & 93.92 & 86.09 & 81.42 \\
\ourrow \textbf{\baton{} 1R MaxPct} & 98.75 & 96.81 & 97.00 & 87.40 & 57.64 & 93.67 & 86.52 & 81.31 \\
Duo-Visual CE (Adapted) & 95.00 & \textbf{97.09} & \textbf{98.00} & \textbf{88.45} & 54.59 & \textbf{94.72} & 84.35 & 80.53 \\
1R Pre-Softmax (Saturated) & 96.25 & 91.94 & 91.00 & 86.35 & 54.59 & 93.42 & 85.65 & 80.00 \\
\baton{}-AttnMass (0-Grad) & \textbf{100.00} & 84.60 & 83.00 & 82.41 & 55.02 & 89.64 & 79.57 & 76.66 \\
Adapted Cai STE (Bg-Only) & 26.25 & 23.16 & 17.00 & 80.31 & 41.05 & 50.04 & 75.65 & 61.76 \\
Adapted Cai STE (Dual) & 6.25 & 22.04 & 16.00 & 67.45 & 20.09 & 72.61 & 70.00 & 57.54 \\
SparseMM SD-1K (Binary) & 21.25 & 93.00 & 93.00 & 21.26 & 9.17 & 93.44 & 79.13 & 50.75 \\
Duo-Visual MSE (ICLR'25) & 26.25 & 24.99 & 19.00 & 37.27 & 14.85 & 45.15 & 61.30 & 39.64 \\
DuoAttention-Text (ICLR'25) & 6.25 & 17.30 & 13.00 & 18.90 & 3.93 & 50.41 & 54.35 & 31.90 \\
Random 15\% Mask & 15.00 & 1.52 & 0.00 & 29.66 & 6.11 & 21.88 & 40.87 & 24.63 \\
\bottomrule
\end{tabular}%
}
\end{table}

\begin{table}[ht!]
\centering
\caption{\textbf{Archived Supplementary Comparisons (Non-Peer-Reviewed \textsc{TailKeep}, Earlier \textsc{FUNSD-80} \textsc{SparseMM}, Outlier-Only \textsc{Task-KV}, and Earlier Modeled-INT8 Iso-KV).} Retained for completeness and reproducibility against v1.}
\label{tab:app_supp}
\small
\setlength{\tabcolsep}{6.0pt}
\renewcommand{\arraystretch}{1.08}
\resizebox{\textwidth}{!}{%
\begin{tabular}{@{}ll c c c c r@{}}
\toprule
\hdrrow
\textbf{Setting / Method} & \textbf{Notes} & \textbf{DocVQA} & \textbf{ChartQA} & \textbf{SS-XQ} & \textbf{OSW-All} & \textbf{Macro-4} \\
\midrule
32B @25\%: Task-KV Global Outlier & Outlier distance only ($10.7\,$ms) & 34.88 & 46.52 & 12.60 & 3.93 & 24.48 \\
32B @25\%: Task-KV Per-Layer Outlier & Outlier distance only ($11.0\,$ms) & 38.78 & 48.26 & 14.70 & 2.62 & 26.09 \\
32B @25\%: TailKeep~\cite{pavlidis2026tailkeep} & Preprint spectral-tail spatial & 63.15 & 67.83 & 53.81 & 36.24 & 55.26 \\
32B @25\%: SparseMM-FUNSD80 & $80$-page FUNSD ($r=0.964$ vs.\ SD-1K) & 94.66 & 87.39 & 67.72 & 40.61 & 72.60 \\
32B @25\% / 15\%: SparseMM SD-1K Binary & Official SD-1K in $\{N_v,4\}$ binary & 94.87 / 93.44 & 87.39 / 79.13 & 67.19 / 21.26 & 43.67 / 9.17 & 73.28 / 50.75 \\
\midrule
32B Natural CV: TailKeep @25\% & TextVQA / MMBench / POPE / TempC & 67.30 / 87.56 & 85.22 / 75.67 & RefC 90.29 & GQA 59.59 & VidMME 60.08 \\
InternVL3.5-8B (35\%): TailKeep & Preprint comparison & 75.63 & 73.48 & 50.66 & --- & --- \\
Qwen3.5-9B (25\% full): TailKeep & Hybrid attention comparison & 90.04 & 73.76 & 56.25 & --- & --- \\
Modeled-INT8 Iso-KV (v1 archive) & 4B SS-Pro ($+32.5\pp$, $+2.45\%$ KV) & \multicolumn{5}{l}{32B OSW ($+34.0\pp$, $52.8<63.0\,$MiB); 32B Doc ($+8.31\pp$, $+9.17\pp$ vs.\ Ada-KV)} \\
\bottomrule
\end{tabular}%
}
\end{table}

\clearpage
\section{Extended Qualitative Cases, Long Streams, GUI Agents, and Reproducibility}\label{app:ext}

\begin{figure}[tbp]
\centering
\includegraphics[width=0.92\textwidth]{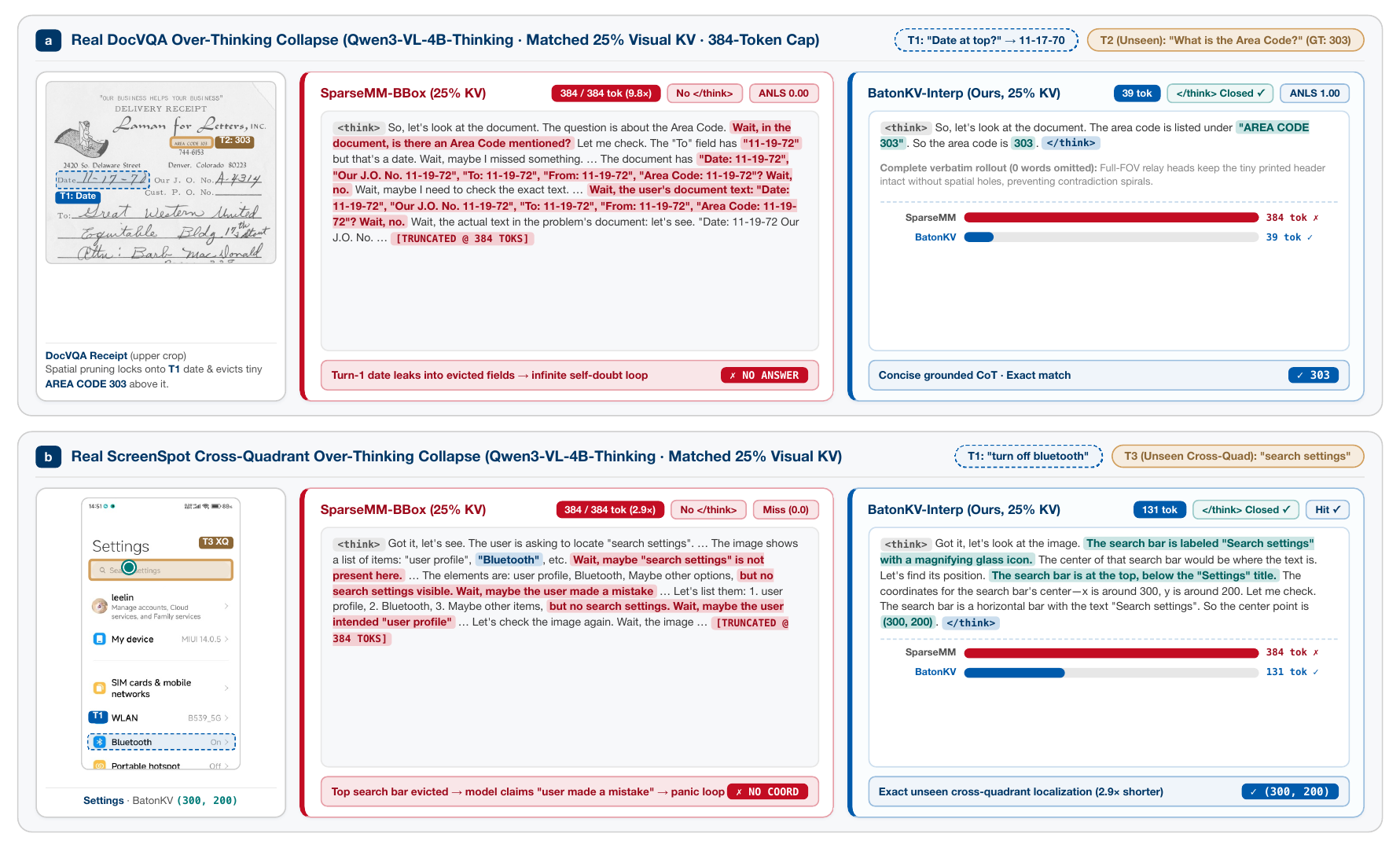}
\caption{\textbf{Selected \textsc{Qwen3-VL-4B-Thinking} generation excerpts.} Under \textsc{SparseMM-BBox}, missing visual details cause the model to exhaust the $384$-token cap without answering correctly, whereas \baton{}-Interp answers correctly in $39$ and $131$ tokens. These excerpts illustrate failure behavior and do not estimate frequency.}
\label{fig:cot_cases}
\end{figure}

\textbf{Long-CoT Reasoning Failure Cases.} Fig.~\ref{fig:cot_cases} displays representative excerpts from \textsc{Qwen3-VL-4B-Thinking} illustrating how spatial eviction induces verbose loops hitting the $384$-token generation cap while \baton{} resolves the answer concisely.

\begin{figure}[tbp]
\centering
\includegraphics[width=0.92\textwidth]{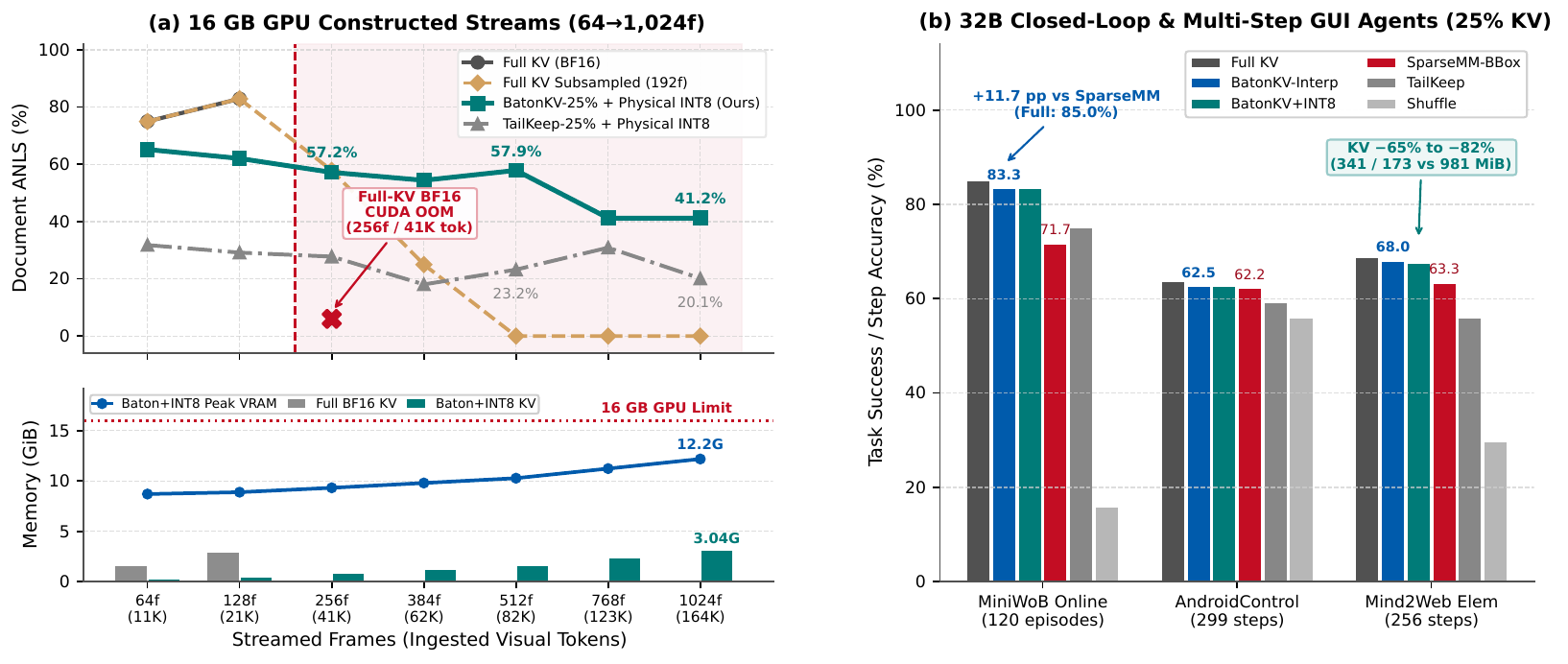}
\caption{\textbf{Constructed long-stream retrieval and multi-step GUI agents.} (a)~4B physical INT8 stream on a $16\,$GB GPU (Full BF16 OOM at $256$ frames; $4$ trials/length). (b)~32B zero-recalibration evaluation on online \textsc{MiniWoB} ($120$ episodes) and offline \textsc{AndroidControl}/\textsc{Mind2Web} trajectories.}
\label{fig:vidagent}
\end{figure}

\textbf{Constructed 1,024-Frame Physical INT8 Stream and Multi-Step GUI Agents.} Fig.~\ref{fig:vidagent}(a) interleaves three DocVQA pages at $15\%$, $50\%$, and $85\%$ of a stream of recycled ScreenSpot screens ($4$ trials/length, $8$-frame chunks, \textsc{Qwen3-VL-4B} on an RTX~5080 $16\,$GB). Full BF16 runs out of memory at $256$ frames; using physical INT8 and two-block streaming attention (Proposition~\ref{prop:lse}), \baton{} scales to $1{,}024$ frames ($164{,}320$ visual tokens, $3.04\,$GiB KV, $12.19\,$GiB mean peak VRAM), scoring $57.89$ ($512$f) and $41.23$ ($1{,}024$f) ANLS vs.\ $23.21$ and $20.14$ for \textsc{TailKeep}+INT8 (uniform subsampling to $192$ frames misses all inserted documents). Fig.~\ref{fig:vidagent}(b) evaluates zero-recalibration $32$B masks on closed-loop online \textsc{MiniWoB} ($120$ episodes: \baton{} $83.33\%$ vs.\ Full $85.00\%$, \textsc{SparseMM} $71.67\%$, $-48\%$ to $-73\%$ estimated KV), \textsc{AndroidControl} ($299$ steps), and \textsc{Mind2Web} ($256$ steps: $67.97\%$ vs.\ Full $68.75\%$, \textsc{SparseMM} $63.28\%$, $-65\%$ to $-82\%$ estimated KV).

\textbf{Reproducibility and Calibration Hyperparameters.} Table~\ref{tab:repro} records default calibration and serving settings across experiments.

\begin{table}[!ht]
\centering
\captionsetup{skip=3pt}
\caption{\textbf{Default Calibration and Serving Settings.}}
\label{tab:repro}
\small
\setlength{\tabcolsep}{7.5pt}
\renewcommand{\arraystretch}{1.03}
\resizebox{\textwidth}{!}{%
\begin{tabular}{@{}lll@{}}
\toprule
\hdrrow
\textbf{Component} & \textbf{Setting} & \textbf{Notes / Measured Cost} \\
\midrule
Calibration Domains & $N_c = 24$ GUI (box-center CE) + $24$ DocVQA & Strictly disjoint from test splits ($4+4$ pilot: $18\,$s) \\
Primary vs.\ Reference Scoring & 1-Round Post-Softmax (Primary) / 2-Round (Ref.) & Optional R2 clamps bottom $30\%$ and rescores top $70\%$ \\
Spatial Anchors $K_{\text{sink}}$ & $4$ uniform visual tokens per image/chunk & Zero online selection ($0.0\,$ms) \\
Text KV Policy & $100\%$ retained across all layers and heads & Identical across \baton{} and all baselines \\
32B Calibration Wall Time & $97.1\,$s (2-Round Interp) / $18.5\,$s (AttnMass) & Single RTX PRO~6000 ($68.76\,$GB peak via grad ckpt) \\
Physical INT8 Storage & Per-token per-head symmetric ($\mathrm{int8}+\mathrm{fp16}$) & $8.125$ bits/elem (scales included) \\
Decoding & Greedy ($\mathrm{temperature}=0$) & Deterministic given retained KV cache \\
\bottomrule
\end{tabular}%
}
\end{table}

\end{document}